%% file: main.tex
\documentclass[10pt,twocolumn,letterpaper]{article}

\usepackage{wacv}

\input{preamble}

\definecolor{wacvblue}{rgb}{0.21,0.49,0.74}
\usepackage[pagebackref,breaklinks,colorlinks,allcolors=wacvblue]{hyperref}

\def\confName{WACV}
\def\confYear{2027}

\title{SurgTTE: Distributional Time-to-Event Modeling for Online Surgical Workflow Anticipation}

\author{
Weiyao Tao$^{1}$ \quad
Nisarg A. Shah$^{1}$ \quad
Dehshini Ali$^{2,3}$ \quad
Mingze Xia$^{1}$\\
Shameema Sikder$^{2,3}$ \quad
Vishal M. Patel$^{1}$ \quad
S. Swaroop Vedula$^{2}$\\
{\small $^{1}$Johns Hopkins University, Baltimore, USA \quad
$^{2}$Malone Center for Engineering in Healthcare, Baltimore, USA}\\[-3.44pt]
{\small $^{3}$Wilmer Eye Institute, Johns Hopkins University, Baltimore, USA}\\[-4.55pt]
{\tt\small
weiyao\_tao@163.com \quad
snisarg812@gmail.com \quad
iali12@jh.edu \quad
mxia8@jh.edu}\\[-4.43pt]
{\tt\small
ssikder1@jhmi.edu \quad
vpatel36@jhu.edu \quad
swaroop@jhu.edu}
}

\begin{document}
\maketitle

\AddToHookNext{shipout/foreground}{%
  \put(0.5\paperwidth,-0.924\paperheight){%
    \makebox[0pt][c]{%
      \parbox[t]{0.80\paperwidth}{%
        \normalfont\fontsize{8}{9}\selectfont
        \textcopyright~2027 IEEE. Personal use of this material is permitted. Permission from IEEE must be obtained for all other uses, in any current or future media, including reprinting/republishing this material for advertising or promotional purposes, creating new collective works, for resale or redistribution to servers or lists, or reuse of any copyrighted component of this work in other works.%
      }%
    }%
  }%
}

\begin{abstract}
Surgical workflow anticipation, which involves predicting which step occurs next and when, is critical for proactive operating room assistance. 
Existing methods typically rely on regression for remaining-time prediction, yielding point estimates that do not represent ambiguity in the next event or its timing.
We introduce SurgTTE, an online framework that reframes surgical workflow anticipation as discrete time-to-event distributional modeling. 
In one forward pass, SurgTTE predicts the current step, a competing-risks joint distribution over next-step identity and transition time, and, when completion labels are available, a distribution over time to the end of the current step. These distributions also provide confidence scores without test-time sampling or ensembling, adding no inference cost. Under matched representations, SurgTTE improves next-step accuracy by 6.6 and 6.8 points on the two public cataract datasets and by 14.6 points on Cholec80-40/40. On the highly variable D99 dataset, it improves next-step accuracy from $28.8\%$ to $60.1\%$ over Trans-SVNet and reduces timing error by $21.7\%$ against its feature-matched regression counterpart.
\end{abstract}

\section{Introduction}
Automated intraoperative video analysis is a core component of surgical data science and context-aware operating rooms~\cite{maier2017surgical,padoy2019machine}. AI-enabled video metrics also support surgical education and trainee assessment~\cite{vedula2022artificial}. However, recognizing the current surgical state is insufficient. Proactive assistance such as timely intervention, instrument preparation, and trainee supervision requires anticipating which step will occur next and when the transition will happen~\cite{jin2022trans, yuan2022anticipation}.

Prior work spans two paradigms. Recognition methods estimate the present surgical context (phase, step, activity, or tool labels) and have evolved from CNN/RNN models to temporal convolutional networks and Transformers for long-range video understanding~\cite{twinanda2016endonet,jin2017sv,czempiel2020tecno,gao2021trans,jin2021temporal,liu2023skit,yang2024surgformer,liu2025lovit}, with self-supervised pretraining and surgical foundation models supplying stronger data-efficient representations~\cite{tong2022videomae,assran2023self,shah2025vision,shah2025csmae}. 
Anticipation methods predict remaining surgery duration~\cite{twinanda2018rsdnet}, sparse instrument usage~\cite{rivoir2020rethinking}, future phase or instrument timing~\cite{yuan2021surgical,yuan2022anticipation,zhang2022towards,zhang2024adaptive}, long-term workflow sequences~\cite{boels2025swag}, or future workflow using diffusion-assisted training~\cite{yang2025costodet}.

Most anticipation formulations predict a scalar remaining time until surgery completion or the next occurrence of a phase or instrument, often bounded at a fixed horizon~\cite{twinanda2018rsdnet,marafioti2021catanet,jin2022trans,rivoir2020rethinking,yuan2022anticipation,zhang2022towards}. These regression targets depend on a predefined horizon, and predictions across horizons do not necessarily form a coherent event-time distribution.
A few methods move beyond these targets. Rivoir et al.~\cite{rivoir2020rethinking} introduce uncertainty-aware sparse instrument-usage anticipation, modeling anticipation as per-instrument remaining-time regression truncated at a fixed horizon, while adding uncertainty estimated by Monte-Carlo sampling over that single scalar. SWAG~\cite{boels2025swag} generates long-horizon sequences of future phase identities through a separate generative decoder. However, neither yields a single online distribution that jointly answers which step occurs next, when it transitions, and how confident the event-time prediction is, which are important for proactive and confidence-aware assistance in the operating room.
Point estimates further fail to convey the variability of surgical progression, in which transition timing depends on anatomy, surgeon behavior, and procedural irregularities. Regression models can be augmented with additional confidence indicators, but these are usually added outside the native prediction target and are not ideal for online surgical assistance.
Monte-Carlo dropout~\cite{gal2016dropout}, deep ensembles~\cite{lakshminarayanan2017simple}, and Bayesian neural networks~\cite{neal2012bayesian,graves2011practical} require multiple stochastic passes or several trained models, which is difficult to sustain in a real-time surgical system. Single-pass methods such as deep evidential regression~\cite{amini2020deep} avoid repeated inference, but they require specialized objectives and assume a unimodal predictive distribution over a single continuous target, whereas surgical transitions may have multiple plausible next steps with different plausible transition times.

SurgTTE fills this gap by formulating surgical step anticipation as a discrete time-to-event problem inspired by survival analysis. At each time point, the upcoming transition is the \emph{event}. Event type is the identity of the next step, and event time is the time until that transition occurs, yielding a competing-risks problem in which each candidate next step is a distinct event type.
Following DeepHit~\cite{lee2018deephit}, SurgTTE predicts a joint probability mass function (PMF) over next-step identity and discretized transition time, and additionally predicts the time-to-end of the current step, which helps when boundaries are gradual or when transition/background segments separate adjacent steps. As in discrete-time survival models~\cite{singer1993s,kalbfleisch2002statistical}, the maximum horizon defines the temporal support, with the final bin representing durations at or beyond that horizon. A single forward pass therefore yields next-step identity, transition time, and confidence scores directly from the distribution without test-time sampling or ensembling. In summary, our contributions are:
\begin{itemize}
    \item We propose SurgTTE, which reformulates online surgical anticipation as discrete time-to-event prediction, jointly predicting next-step identity and time-to-transition in one distribution.
    \item We show that single-pass event-time PMFs natively yield confidence scores that support selective prediction without test-time sampling, ensembling, or additional inference cost.
    \item We evaluate SurgTTE performance on three cataract datasets and laparoscopic Cholec80 under matched encoders, showing improved next-step anticipation and stronger robustness than regression-based baselines as the anticipation horizon increases.
\end{itemize}

\section{Related Work}

\subsection{Surgical workflow recognition and video representation learning}
Surgical workflow recognition aims to infer the current procedural context from surgical video, including phases, steps, activities, or tool-related states. 
Early deep models combined convolutional visual features with recurrent temporal modeling for phase recognition~\cite{twinanda2016endonet,jin2017sv}. Temporal convolutional and multi-stage designs improved online consistency and long-range reasoning~\cite{czempiel2020tecno,ramesh2021multi,yi2019hard}. More recent Transformer-based methods such as Trans-SVNet, GLSFormer, SKiT, SurgFormer, and LoViT further model long videos and phase-transition structure~\cite{gao2021trans,shah2023glsformer,liu2023skit,yang2024surgformer,liu2025lovit,perez2024must,li2025semivt}. 
Alongside these architectural advances, self-supervised pretraining and surgical foundation models such as VideoMAE, JEPA-style encoders, and CSMAE provide strong data-efficient representations~\cite{tong2022videomae,assran2023self,shah2025vision,shah2025csmae}. While these methods provide strong representations for current state recognition, they do not model future state transitions.
SurgTTE builds on such foundation-model features for online recognition and extends the objective to predict the next step and time to transition.

\subsection{Surgical workflow anticipation}

Surgical workflow anticipation predicts future procedural information from the current observation, and prior work largely falls into three groups. The first estimates remaining surgery duration (RSD) via CNN--RNN models, progress-based supervision, Bayesian LSTM ensembles, or Transformer temporal modeling~\cite{twinanda2018rsdnet,marafioti2021catanet,wang2023real,loukas2024prediction,wu2023nonlinear}. RSD supports operating-room scheduling but predicts a global remaining time rather than the identity and timing of the immediate next step. The second anticipates the next instrument or phase as remaining-time regression, predicting the time until the next occurrence within a fixed horizon. Rivoir et al.~\cite{rivoir2020rethinking} add Monte-Carlo uncertainty over the per-instrument scalar target. Other methods incorporate instrument interactions, recognized signals, or graph-based spatial-temporal cues~\cite{yuan2021surgical,yuan2022anticipation,zhang2022towards,zhang2024adaptive}. The third uses generative models for future sequence generation. SWAG~\cite{boels2025swag} produces future phase-identity sequences with a separate generative decoder, and CoStoDet-DDPM~\cite{yang2025costodet} adds a stochastic diffusion branch during training that is discarded at inference. Across these groups, anticipation is formulated as global duration, per-phase scalar time, or generated sequences. These methods are valuable for instrument occurrence, horizon-based phase prediction, or long-term workflow forecasting, but they do not model the immediate transition as a joint event-time outcome. SurgTTE instead predicts a single joint PMF over next-step identity and discretized transition time. This distribution directly yields the predicted next event, its transition time, cumulative event probabilities, and distribution-derived confidence scores.

\subsection{Survival analysis and competing-risks time-to-event modeling}
Survival analysis is a well-established framework for time-to-event prediction, from classical proportional-hazards and competing-risks formulations~\cite{cox1972regression,fine1999proportional,ishwaran2008random} to modern deep survival models~\cite{katzman2018deepsurv,yu2011learning,gensheimer2019scalable,kvamme2021continuous,wiegrebe2024deep}. Discrete-time methods such as DeepHit~\cite{lee2018deephit} estimate a joint distribution over discretized time intervals and mutually exclusive competing events. SurgTTE adapts this methodology to surgical video understanding by treating the transition to each potential future step as a distinct competing risk. To the best of our knowledge, SurgTTE is the first to model surgical workflow anticipation as a discrete-time competing-risks survival formulation, shifting from deterministic point-estimate regression to probabilistic distribution estimation.

\subsection{Uncertainty estimation}
Prediction confidence or uncertainty is important for potential operating room deployment, where uncertain predictions should be identified before informing downstream decisions. General-purpose uncertainty estimators include MC-dropout, which averages many stochastic forward passes~\cite{gal2016dropout},  and deep ensembles, which combine
predictions from multiple independently trained
models~\cite{lakshminarayanan2017simple}. These approaches can be effective, but they increase inference cost, storage, or training complexity.
Evidential regression provides single-pass uncertainty~\cite{amini2020deep}, but it relies on a Gaussian likelihood, a normal--inverse--gamma prior, and a specialized evidential objective, yielding a unimodal density over a single continuous target. This is not ideal for surgical anticipation, where fuzzy step boundaries, anatomical variation, occlusion, smoke, or bleeding can produce asymmetric or multi-modal transition-time patterns.
In surgical anticipation, prior work has obtained uncertainty through Bayesian test-time sampling~\cite{rivoir2020rethinking} or auxiliary stochastic training mechanisms, such as the training-time diffusion branch in CoStoDet-DDPM~\cite{yang2025costodet}. These approaches require either multiple inference passes or complex auxiliary architectures.
SurgTTE instead derives confidence directly from the discrete event-time distribution it predicts in a single forward pass, with no sampling, ensembling, auxiliary uncertainty module, or unimodal parametric assumption.
We analyze the confidence scores by how well the scores discriminate lower-error from higher-error predictions through (i) selective prediction~\cite{geifman2017selective}, which tracks retained-set MAE as low-confidence predictions are abstained, and (ii) confidence--error correlation. Calibration of the predicted distributions is evaluated separately in Sec.~\ref{sec:eval_conf} and the supplement~\cite{guo2017calibration}.

\begin{figure*}[htp!]
  \centering
  \includegraphics[width=1.0\linewidth]{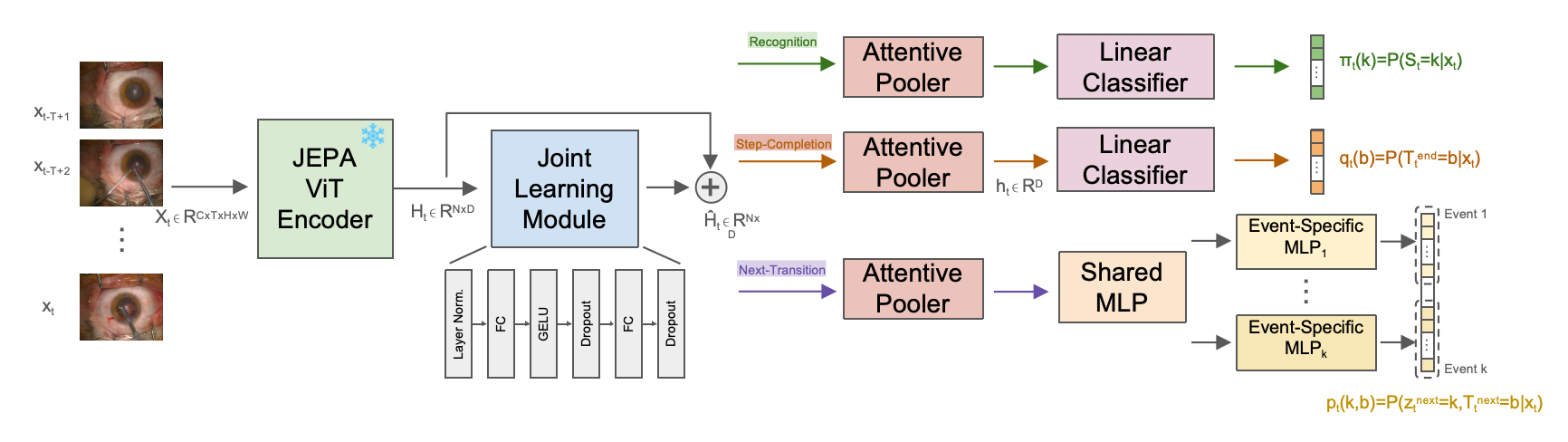}
  \vskip -10pt
\caption{Overview of SurgTTE. A frozen JEPA ViT encoder maps an online clip $\mathbf{X}_t$ to tokens $\mathbf{H}_t$, which a lightweight joint learning module refines to $\tilde{\mathbf{H}}_t$ via a residual connection. Three learnable queries attend to $\tilde{\mathbf{H}}_t$ and drive three heads: recognition ($\pi_t$, current step), next-transition (joint PMF $p_t(k,b)$ over next-step identity and time bin), and, when step-completion labels are available, completion (time-to-end PMF $q_t(b)$).}
\label{fig:model_overview}
\end{figure*}

\section{Method}

SurgTTE formulates online surgical workflow understanding as joint recognition and discrete time-to-event anticipation. Given the visual context at time $t$, it predicts the current step, a competing-risks distribution over the next-step identity and transition time, and, when between-step (background) labels are available, the remaining time until the current step ends. 

The architecture combines a frozen surgical video encoder, a lightweight joint learning module (JLM), and task-specific prediction heads. Discrete-time competing risks matches surgical workflow because only one step can occur next, but multiple candidate next steps and transition times may be plausible from the current context. SurgTTE predicts a joint distribution over next-step identity and discretized transition time, supporting recognition, anticipation, timing estimation, and distribution-derived confidence scores in a single online pass, which could facilitate proactive assistance while identifying potentially unreliable predictions.

\subsection{Problem Setup and Notations}

\paragraph{Model input.} 
Let a surgical video be $\mathcal{V}=\{\mathbf{x}_t\}_{t=1}^{N}$, where $\mathbf{x}_t\in\mathbb{R}^{H\times W\times 3}$ is the frame at time index $t$. For online inference, the model observes a clip $\mathbf{X}_t\in\mathbb{R}^{3\times L\times H\times W}$ of $L$ frames ending at $t$. Each frame has a step label $s_t\in\mathcal{S}=\{0,1,\dots,K\}$, where $0$ denotes background when available and $\mathcal{S}_{\mathrm{step}}=\{1,\dots,K\}$ denotes surgical steps.

\paragraph{Learning objectives.}
We jointly perform (i) step recognition and (ii) step anticipation.
For recognition, the target is the current step $s_t$.
For anticipation, we consider step transitions as time-to-event outcomes and predict (a) which step will occur next and (b) when the transition will occur.
In datasets with explicit background activity, we also predict when the current step ends (i.e., the time until end of $s_t$).

\paragraph{Discrete-time survival analysis for step anticipation.}
Survival analysis models time until an event occurs; in competing-risks settings, each sample has an event type $Z$ and event time $T$, with mutually exclusive event types~\cite{fine1999proportional}. Following DeepHit~\cite{lee2018deephit}, we estimate a discrete joint distribution over event types and time intervals rather than a parametric hazard. We train on observed transitions: frames with no future observed step are masked from the next-transition loss, and beyond-horizon durations are assigned to the final bin.

We adapt this to online surgical anticipation by treating the next non-background step segment as the event type $z_t^{\mathrm{next}}$ and its time-to-transition as $\tau_t^{\mathrm{next}}$. When background segments are annotated, we also model current-step completion time $\tau_t^{\mathrm{end}}$. Completion supervision is applied only inside active step segments, while background frames are masked from the completion loss.

To avoid scalar time regression, we discretize continuous time into $B=\lceil H_{\max}/\Delta\rceil$ bins using bin width $\Delta$ and horizon $H_{\max}$:
\begin{equation}
T_t^{\mathrm{next}}=
\min\left(\left\lfloor \tau_t^{\mathrm{next}}/\Delta \right\rfloor+1,\;B\right).
\end{equation}
Here $H_{\max}$ defines the support of the event-time distribution, not a horizon-specific binary target. The completion head uses the same discretization rule with its own horizon and bin width when these differ.

For $k\in\mathcal{S}_{\mathrm{step}}$ and $b\in\{1,\dots,B\}$, SurgTTE predicts the competing-risks joint PMF
\begin{equation}
p_t(k,b)=
P\!\left(z_t^{\mathrm{next}}=k,\,
T_t^{\mathrm{next}}=b\mid\mathbf{X}_t\right),
\;
\textstyle\sum_{k,b}p_t(k,b)=1.
\end{equation}
When applicable, the completion head predicts $q_t(b)=P(T_t^{\mathrm{end}}=b\mid\mathbf{X}_t)$ for $b\in\{1,\dots,B_{\mathrm{end}}\}$.

All outputs are derived from these distributions in one forward pass. The predicted next step is $k^\star=\arg\max_k\sum_b p_t(k,b)$, with time estimate $\hat{\tau}_t^{\mathrm{next}}=\sum_b m_b p_t(k^\star,b)/\sum_b p_t(k^\star,b)$, where $m_b$ is the bin midpoint. For completion, $\hat{\tau}_t^{\mathrm{end}}=\sum_b m_b^{\mathrm{end}}q_t(b)$. For IBS, the all-cause next-step survival is
\begin{equation}
\label{eq:survival}
\hat{S}_t(b)=1-\sum_{k\in\mathcal{S}_{\mathrm{step}}}\sum_{j\le b}p_t(k,j).
\end{equation}
For TEC, the completion survival is $\hat{S}_{t}^{\mathrm{end}}(b)=1-\sum_{j\le b}q_t(j)$. The same distributions also yield the confidence scores used in Sec.~\ref{sec:eval_conf}.

\subsection{Model Architecture}

\paragraph{Visual Backbone and Joint Learning Module.}
A frozen JHU-VPT (JEPA) encoder~\cite{shah2025vision} maps the input clip to $M$ spatio-temporal tokens of dimension $D$,
\begin{equation}
\mathbf{H}_t=f_{\theta}(\mathbf{X}_t)\in\mathbb{R}^{M\times D}.
\end{equation}
A lightweight Joint Learning Module (JLM) uses a residual connection to refine these representations while keeping the encoder fixed:
\begin{equation}
\tilde{\mathbf{H}}_t
=
\mathbf{H}_t+\phi\!\left(\mathrm{LN}(\mathbf{H}_t)\right),
\end{equation}
Here, $\mathrm{LN}$ denotes layer normalization and $\phi(\cdot)$ is a position-wise multilayer perceptron (MLP) with nonlinearity and dropout.

\paragraph{Attentive Probing and Multi-Task Heads.}
For each available task $m\in\{\mathrm{rec},\mathrm{next},\mathrm{end}\}$, denoting recognition, next transition, and step completion, respectively, a learnable query $\mathbf{q}^{(m)}\in\mathbb{R}^{D}$ attends to $\tilde{\mathbf{H}}_t$:
\begin{equation}
\mathbf{h}^{(m)}_t
=
\mathrm{Softmax}\!\left(
\frac{\mathbf{q}^{(m)}(\tilde{\mathbf{H}}_t\mathbf{W}_K)^\top}{\sqrt{D}}
\right)
\tilde{\mathbf{H}}_t\mathbf{W}_V .
\end{equation}
The matrices $\mathbf{W}_K$ and $\mathbf{W}_V$ are learned key and value projections. The recognition head maps $\mathbf{h}^{(\mathrm{rec})}_t$ to class probabilities $\boldsymbol{\pi}_t$ over $\mathcal{S}$; the next-transition head maps $\mathbf{h}^{(\mathrm{next})}_t$ to $KB$ logits, normalized by one softmax to form $p_t(k,b)$; and, when completion labels are available, the completion head maps $\mathbf{h}^{(\mathrm{end})}_t$ to $q_t(b)$.

\paragraph{Training Objective.}
The JLM and task heads are trained with the JEPA backbone frozen:
\begin{equation}
\mathcal{L}
=
\mathcal{L}_{\mathrm{rec}}
+
\lambda_{\mathrm{end}}\mathcal{L}_{\mathrm{end}}
+
\lambda_{\mathrm{next}}\mathcal{L}_{\mathrm{next}} .
\end{equation}
$\mathcal{L}_{\mathrm{rec}}$ is class-weighted cross-entropy on $\boldsymbol{\pi}_t$, $\mathcal{L}_{\mathrm{end}}$ is weighted cross-entropy on $q_t(b)$ when completion labels are available, and $\lambda_{\mathrm{end}}$ and $\lambda_{\mathrm{next}}$ are their task weights. For the set $\mathcal{I}_{\mathrm{next}}$ of samples with observed next-step events, the DeepHit-style transition loss is
\begin{equation}
\mathcal{L}_{\mathrm{next}}
=
-\frac{1}{|\mathcal{I}_{\mathrm{next}}|}
\sum_{i\in\mathcal{I}_{\mathrm{next}}}
w_{z_i}\log p_i(z_i,T_i)
+
\alpha\mathcal{L}_{\mathrm{rank}} .
\end{equation}
Here, $w_{z_i}$ is the class weight for observed event $z_i$, and $\alpha$ weights the ranking term. With cumulative incidence $F_i(k,b)=\sum_{j\le b}p_i(k,j)$, we use the pairwise ranking penalty
\begin{equation}
\mathcal{L}_{\mathrm{rank}}
=
\frac{1}{|\mathcal{P}|}
\sum_{(i,j)\in\mathcal{P}}
\exp\!\left(
-\frac{F_i(z_i,T_i)-F_j(z_i,T_i)}{\sigma}
\right),
\end{equation}
where $\mathcal{P}=\{(i,j):z_i=z_j,\;T_i<T_j\}$ contains same-event ordered pairs in the minibatch. The smoothing parameter $\sigma$ controls the sharpness of the ranking penalty.

\paragraph{Extension to right-censored videos.}
Recordings that end prior to the next transition can be included without changing the architecture.  If recording $i$ ends at bin $c_i$, the exact transition time is unknown, but the observation
  establishes $T_i>c_i$. The exact-event likelihood is therefore replaced by the standard right-censored survival likelihood:
\begin{equation}
\mathcal{L}_{\mathrm{cens},i}
=-\log S_i(c_i),\quad
S_i(c_i)=1-\sum_k\sum_{b\leq c_i}p_i(k,b).
\label{eq:censored_loss}
\end{equation}
Observed samples retain $-\log p_i(z_i,T_i)$. In the ranking term, a censored sample is utilized only as the subsequent observation in a pair where the fully observed event occurs before $c_i$, so their relative ordering is known. The completion head is handled analogously using $-\log\sum_{b>c_i}q_i(b)$. This extension allows truncated recordings to provide valid training supervision rather than being discarded, while its evaluation is left for future work.

\section{Experiments}
\subsection{Datasets and Setup}

\paragraph{Datasets.}
We evaluate on four surgical video datasets spanning public and internal sources, ophthalmic and laparoscopic procedures, and a wide range of durations. The three cataract datasets use a frozen cataract foundation encoder~\cite{shah2025vision}. Cholec80 uses laparoscopic backbones. 
Our controlled comparisons reuse the same visual representations, while the prediction heads and training objectives differ (regression versus time-to-event formulation, Sec.~\ref{sec:anticipation}).
\begin{itemize}\itemsep2pt
    \item \textbf{Cataract-1k-303}: 303 videos sampled from Cataract-1K~\cite{ghamsarian2024cataract} (25\,fps, $512\times324$, 10 steps, mean 7.2\,min, SD 3.3). We manually annotated surgical step boundaries and will release the annotations separately.
    \item \textbf{Cataract-101}~\cite{schoeffmann2018cataract}: 101 open-source cataract videos (25\,fps, $720\times540$, 10 steps, mean 8.3\,min, SD 3.0).
    \item \textbf{D99}: an internal set of 99 cataract videos, mostly performed by ophthalmology residents (59\,fps, $640\times480$, 11 steps); longer and more variable than the public sets (mean 32.0\,min, SD 22.8), reflecting trainee operative variability. 
    \item \textbf{Cholec80}~\cite{twinanda2016endonet}: 80 laparoscopic cholecystectomy
videos (25\,fps, 7 phases, mean 38.4\,min, SD 17.1), a cross-domain benchmark.
We use two standard splits: the recognition split~\cite{czempiel2020tecno}
(videos 1--40 / 41--48 / 49--80 for train/val/test) and the anticipation
split~\cite{gao2021trans,yuan2022anticipation} (60 train / 20 test). The latter
specifies only train/test counts, so for checkpoint selection we hold out 4 of
the 20 evaluation videos as the validation set and report test metrics on the remaining 16 videos.
    
\end{itemize}

\noindent\textbf{Metrics.} 
We report step recognition and next-step anticipation as multi-class classification (Accuracy, Precision, Recall, Jaccard), and time prediction (time-to-next-step and time-to-end-of-current-step) by mean absolute error (MAE) and the integrated Brier score (IBS). The confidence scores are defined in Sec.~\ref{sec:eval_conf}.

\noindent\textbf{Baselines.}
For step recognition, our primary evaluation focuses on frozen-encoder representations using a matched attentive probing setup, where we compare SurgTTE against baseline probes applied to cataract-pretrained VideoMAE~\cite{tong2022videomae} and JHU-VPT (JEPA) encoder~\cite{shah2025vision}.
We additionally include original Trans-SVNet~\cite{gao2021trans} as a fully supervised reference. Since its ResNet-50 encoder is fine-tuned end-to-end on each dataset, it acts as a fully supervised reference rather than a direct frozen-encoder counterpart.
For anticipation, we compare against the original Trans-SVNet~\cite{jin2022trans} regression model across all datasets. To isolate the impact of our output formulation on the cataract datasets, our primary controlled comparison is JEPA-Reg, which pairs the identical frozen JEPA encoder with a Trans-SVNet-style remaining-time regression head (Sec.~\ref{sec:anticipation}). On the cross-domain Cholec80 benchmark where the cataract encoder does not apply, we compare Trans-SVNet against two SurgTTE variants that swap the visual backbone while retaining our task heads: TSV-SurgTTE (using Trans-SVNet's fused spatial--temporal representation) and R50-LFB-SurgTTE (using ResNet-50 spatial embeddings with long-term temporal context).
Because the regression baselines yield deterministic point estimates rather than distributions, we derive their next-step identity and time-to-next-step predictions as described in Sec.~\ref{sec:anticipation}. Integrated Brier Score is undefined for these models (denoted as ``--''). We do not add stochastic uncertainty baselines (e.g., MC dropout and ensembles) because their reliance on multiple forward passes conflicts with our single-pass online setting. Our confidence scores are derived directly from the predicted distributions and evaluated in Sec.~\ref{sec:eval_conf}.

\noindent\textbf{Implementation Details.}
Our model is implemented in PyTorch and trained on an NVIDIA Tesla T4 GPU using a frozen JEPA-pretrained ViT-Base backbone~\cite{shah2025vision}. Input videos are subsampled to 1 fps and resized to $250 \times 250$ pixels. During training, we apply random $224 \times 224$ cropping, horizontal flipping, and color jittering. The network is optimized for 30 epochs using AdamW (learning rate $1 \times 10^{-5}$, weight decay $5 \times 10^{-4}$) with a batch size of 14 clips (each containing 16 frames). Attentive probing is used for all three tasks, and the joint objective is optimized with equal task weights. For the next-transition head, we set the ranking-loss weight $\alpha=0.2$ and smoothing $\sigma=0.7$. The prediction horizon is capped at the 95th percentile of per-dataset training durations, and the bin size is chosen to yield 15--25 bins, balancing temporal granularity with optimization stability. 

\paragraph{Inference Speed.} SurgTTE processes one 16-frame clip (native $512\times324$ frames, encoded at $224\times224$) in $109.5\pm1.1$\,ms on a Tesla T4 GPU (9.1 clips/s). The model uses a fixed-length temporal context window, giving constant online inference speed independent of total video duration and anticipating events up to the dataset horizon.

\subsection{Step Recognition}

We compare frozen-encoder representations under matched attentive probing on VideoMAE~\cite{tong2022videomae} and JHU-VPT (JEPA)~\cite{shah2025vision}. We keep the encoder frozen and train only a lightweight attentive probe for current step classification. SurgTTE is trained with the same frozen JEPA encoder. We additionally report Trans-SVNet~\cite{gao2021trans}, whose ResNet-50 encoder is fine-tuned end-to-end per cataract dataset as a fully supervised, dataset-specific encoder.

\begin{table}[t]
\centering
\caption{Comparison of step recognition accuracy (\%) across three cataract datasets. VideoMAE, JHU-VPT, SurgTTE are evaluated with a frozen encoder using attentive probing. Trans-SVNet encoder is fine-tuned end-to-end per dataset.}
\label{tab:step_recognition_results}
\resizebox{0.88\columnwidth}{!}{%
\begin{tabular}{lcccc}
\toprule
\textbf{Dataset} & \textbf{VideoMAE} & \textbf{JHU-VPT (JEPA)} & \textbf{Trans-SVNet} & \textbf{SurgTTE} \\
\midrule
Cataract-1k-303 & 70.03 & 83.65 & \textbf{91.26} & 90.30 \\
Cataract-101    & 79.31 & 89.82 & 85.90 & \textbf{90.47} \\
D99             & 66.13 & 77.20 & 55.34 & \textbf{77.23} \\
\bottomrule
\end{tabular}%
}
\end{table}

As shown in Table~\ref{tab:step_recognition_results}, SurgTTE remains competitive on step recognition despite being optimized for additional time-to-event anticipation task. It achieves the best accuracy on Cataract-101 and D99 and is comparable to the end-to-end fine-tuned Trans-SVNet on Cataract-1k-303. These results indicate that SurgTTE retains strong recognition ability. We next ask whether SurgTTE can anticipate which step occurs next and when the transition happens.

\subsection{Time-to-Event Anticipation}
\label{sec:anticipation}

\noindent\textbf{Tasks and baselines.}
We evaluate three sub-tasks: next-step classification (NSC), time-to-next-step (TNS), and time-to-end-of-current-step (TEC). Our primary supervised baseline is Trans-SVNet~\cite{jin2022trans}, a strong surgical-workflow model representing the regression paradigm commonly used in prior anticipation work. To separate the output formulation from the encoder, we add JEPA-Reg, a feature-matched control pairing the same frozen JEPA encoder~\cite{shah2025vision} with a Trans-SVNet-style regression head. SurgTTE keeps the same encoder but replaces the regression head with our distributional time-to-event heads. 
This comparison evaluates SurgTTE configuration under a fixed visual representation.

\noindent\textbf{Adapting Trans-SVNet output to our targets.}
Trans-SVNet regresses the remaining time $r_t(k)$ to every step $k$ rather than predicting the next step directly. 
We decode the next step and its timing as
$\hat{z}_t^{\mathrm{next}}
=\arg\min_{k\in\mathcal{C}_t} r_t(k)$ and
$\hat{\tau}_t^{\mathrm{next}}
=\min_{k\in\mathcal{C}_t} r_t(k)$,
where $\mathcal{C}_t$ is the set of non-current surgical-step classes.
This yields no time-to-end output, so Trans-SVNet has no TEC (``--''). For a fair regression comparison, we equip JEPA-Reg with an explicit TEC regression head on the cataract datasets with between-step labels.

\noindent\textbf{Extending to the laparoscopic domain (Cholec80).}
SurgTTE's formulation and losses are encoder-agnostic. To test its generalizability beyond cataract surgery, we further evaluate in a second surgical domain, Cholec80, using laparoscopic feature extractors appropriate for that domain. Its 7 annotated phases form the competing event set in the same way as cataract steps.
The Trans-SVNet and ResNet-50 feature extractors are fine-tuned on Cholec80 training set following their native protocol, then frozen when training the SurgTTE heads. 
TSV-SurgTTE reuses the Trans-SVNet representation, but its prediction heads are trained separately with the representation frozen:
\begin{itemize}\itemsep2pt
\item \textbf{Trans-SVNet}: the original Trans-SVNet model fine-tuned end-to-end on Cholec80.
\item \textbf{TSV-SurgTTE}: our task heads attached to the frozen output $z_t$ of the Trans-SVNet hybrid embedding-aggregation Transformer fine-tuned on the same Cholec80 training partition. This is the same representation used by Trans-SVNet for its own predictions.
\item \textbf{R50-LFB-SurgTTE}: our task heads attached to Trans-SVNet's per-frame ResNet-50 spatial embeddings, with temporal context incorporated from stored frame-level features.
\end{itemize}
Following the Trans-SVNet protocol, we set the prediction horizon to 5\,min for all Cholec80 comparisons.

\noindent\textbf{Metrics.}
For NSC, we report accuracy and macro-averaged precision, recall, and Jaccard, so infrequent steps contribute equally to common ones. For TNS and TEC, we report MAE in seconds. For SurgTTE, TNS is decoded by selecting the time distribution associated with the predicted next-step class and taking its expectation over bin centers; TEC is decoded as the expectation of the completion-time distribution. Regression baselines use their scalar time predictions. We evaluate the predicted survival curves using the Integrated Brier Score (IBS)~\cite{graf1999assessment}, which averages over the prediction horizon the squared error between the predicted survival probability and the observed binary indicator that the event has not yet occurred. For TNS, the predicted survival probability is the all-cause next-transition survival from Eq.~\eqref{eq:survival}. For TEC, it is the predicted survival of the current step ending. Lower values indicate better overall probabilistic accuracy. Because the regression baselines output only a scalar time, they do not provide the survival probabilities required by IBS; these entries are denoted by ``--''. TEC is not defined on Cholec80, which lacks between-step labels.

\begin{table*}[t]
\centering
\caption{Quantitative comparison of next-step anticipation and timing prediction.
NSC: next-step classification ($\%$, $\uparrow$), TNS / TEC: time-to-next-step / time-to-end-of-current-step, MAE in seconds ($\downarrow$) and integrated Brier score IBS\,$\in[0,1]$ ($\downarrow$).
Point predictions are PMF expectations. Fixed-horizon benchmarks use the standard $[0,H_{\max}]$ target range~\cite{yuan2022anticipation}.
JEPA-Reg is a feature-matched regression baseline (frozen JEPA + Trans-SVNet-style regression head), TSV-SurgTTE and R50-LFB-SurgTTE swap the encoder/backbone and use our formulation (see text).
Best per block in \textbf{bold}; ``--'' marks undefined metrics.}
\label{tab:main_results_all_tasks}
\scriptsize
\setlength{\tabcolsep}{5pt}
\renewcommand{\arraystretch}{0.95}
\begin{tabular}{@{}llcccccccc@{}}
\toprule
\multirow{2}{*}{\textbf{Dataset}} &
\multirow{2}{*}{\textbf{Model}} &
\multicolumn{4}{c}{\textbf{NSC} $\uparrow$} &
\multicolumn{2}{c}{\textbf{TNS} $\downarrow$} &
\multicolumn{2}{c}{\textbf{TEC} $\downarrow$} \\
\cmidrule(lr){3-6}\cmidrule(lr){7-8}\cmidrule(l){9-10}
& & \textbf{Acc} & \textbf{Jac} & \textbf{Prec} & \textbf{Rec}
  & \textbf{MAE} & \textbf{IBS}
  & \textbf{MAE} & \textbf{IBS} \\
\midrule

\multirow{3}{*}{Cataract-1k-303 ($H_{\max}{=}160$\,s)}
& Trans-SVNet     & 75.36 & 45.26 & 58.93 & 63.26 & 40.86 & -- & -- & -- \\
& JEPA-Reg        & 80.80 & 44.89 & 52.84 & 70.72 & 23.69 & -- & 35.66 & -- \\
& SurgTTE         & \textbf{87.43} & \textbf{70.92} & \textbf{81.34} & \textbf{83.87} & \textbf{17.25} & \textbf{0.0847} & \textbf{15.67} & \textbf{0.0833} \\
\midrule

\multirow{3}{*}{Cataract-101 ($H_{\max}{=}180$\,s)}
& Trans-SVNet     & 73.25 & 45.09 & 57.40 & 59.72 & 35.65 & -- & -- & -- \\
& JEPA-Reg        & 81.02 & 61.49 & 71.86 & 75.36 & 26.94 & -- & 51.11 & -- \\
& SurgTTE         & \textbf{87.81} & \textbf{71.36} & \textbf{82.87} & \textbf{82.10} & \textbf{23.25} & \textbf{0.1019} & \textbf{23.49} & \textbf{0.1134} \\
\midrule

\multirow{3}{*}{D99 ($H_{\max}{=}1000$\,s)}
& Trans-SVNet     & 28.80 & 2.40 & 2.40 & 8.33 & 365.73 & -- & -- & -- \\
& JEPA-Reg        & 58.11 & 20.50 & 28.53 & 39.79 & 239.19 & -- & 239.21 & -- \\
& SurgTTE         & \textbf{60.05} & \textbf{32.85} & \textbf{47.11} & \textbf{51.69} & \textbf{187.36} & \textbf{0.1541} & \textbf{174.84} & \textbf{0.1594} \\
\midrule

\multirow{3}{*}{Cholec80-40/40 ($H_{\max}{=}300$\,s)}
& Trans-SVNet         & 66.46 & 34.98 & 44.14 & 47.17 & 73.91 & -- & -- & -- \\
& TSV-SurgTTE     & \textbf{81.02} & \textbf{55.23} & \textbf{76.09} & \textbf{68.64} & 71.44 & \textbf{0.1723} & -- & -- \\
& R50-LFB-SurgTTE & 72.10 & 50.03 & 64.48 & 66.10 & \textbf{70.75} & 0.2292 & -- & -- \\
\midrule

\multirow{3}{*}{Cholec80-60/20 ($H_{\max}{=}300$\,s)}
& Trans-SVNet         & 68.58 & 33.09 & 47.19 & 41.34 & 69.01 & -- & -- & -- \\
& TSV-SurgTTE     & \textbf{78.24} & 48.98 & 63.56 & \textbf{65.16} & \textbf{66.48} & \textbf{0.1672} & -- & -- \\
& R50-LFB-SurgTTE & 70.11 & \textbf{49.28} & \textbf{65.64} & 63.53 & 67.28 & 0.2146 & -- & -- \\
\bottomrule
\end{tabular}
\vspace{-1.5mm}
\end{table*}

\noindent\textbf{Results.}
Our evaluation spans three cataract datasets and two Cholec80 splits. 
Table~\ref{tab:main_results_all_tasks} shows three main findings.

\textit{(i) Distributional time-to-event modeling consistently improves next-step classification accuracy.} Against feature-matched JEPA-Reg, SurgTTE gains $6.6$ and $6.8$ accuracy points on Cataract-1k-303 and Cataract-101. On the highly variable D99 set, it reaches 60.05\% accuracy, outperforming both JEPA-Reg (58.11\%) and Trans-SVNet (28.80\%). For Cholec80, our formulation raises accuracy by 14.6 and 9.7 points over the Trans-SVNet baseline on the 40/40 and 60/20 splits.

\textit{(ii) Temporal anticipation improves alongside classification gains.} SurgTTE achieves the lowest time-to-next-step (TNS) and time-to-end (TEC) MAE across both timing tasks on all three cataract datasets. On long-horizon D99, it reduces TNS MAE by 21.7\% (187.36\,s vs.\ 239.19\,s) and TEC MAE by 26.9\% (174.84\,s vs.\ 239.21\,s) compared to feature-matched JEPA-Reg. On Cholec80, the best SurgTTE variant improves TNS MAE over Trans-SVNet by 3.16\,s (40/40) and 2.53\,s (60/20).

\textit{(iii) SurgTTE yields event-time distributions with low integrated probabilistic error.} SurgTTE obtains TNS/TEC IBS values of $0.0847/0.0833$ on Cataract-1k-303 and a TNS IBS of $0.1672$ on Cholec80-60/20. IBS evaluates the complete predicted survival curves and complements the point-estimate MAE results. Because deterministic point-estimate regression baselines lack native predictive distributions, IBS is undefined for those models.

\subsection{Horizon Study on Cholec80}
\label{sec:horizon}
We vary the maximum anticipation horizon from 5 to 20\,minutes (fixed 20\,s bin size) on the 40/40 and 60/20 Cholec80 splits, comparing Trans-SVNet, TSV-SurgTTE, and R50-LFB-SurgTTE (Sec.~\ref{sec:anticipation}). In Table~\ref{tab:cholec80_horizon_compact}, TSV-SurgTTE retains 77--81\% next-step accuracy, while Trans-SVNet degrades to nearly random prediction (e.g., 14.3\% and 8.6\% at 10 and 15\,min on 40/40).
TNS MAE must be interpreted jointly with next-step identity. At 15\,min, Trans-SVNet yields MAE of 4.46 and 4.26\,min, but its NSC accuracy is only 8.6\% and 8.4\% on the two splits. Most timing estimates are therefore associated with the wrong next event. Identity and timing also summarize different aspects of the SurgTTE output: NSC uses the event marginal, whereas MAE uses the conditional expected time on the selected event. TSV-SurgTTE preserves 77--78\% NSC despite higher long-horizon MAE, while R50-LFB-SurgTTE yields more accurate long-horizon timing predictions and retains accurate event prediction.
In summary, these results show that modeling the joint distribution over next step and transition time is more robust for long-horizon anticipation than regressing remaining time. Detailed metrics and plots are provided in the supplementary material.

\begin{table}[t]
\centering
\caption{
Horizon study on Cholec80.
Next-step identity accuracy $z_t^{\mathrm{next}}$ (\%, higher is better) and time-to-next-step MAE $T_t^{\mathrm{next}}$ (min, lower is better) at horizons of 5--20\,min. SurgTTE-based models preserve identity accuracy as the horizon grows, while the regression baseline degrades and becomes unstable. SurgTTE variants use a fixed bin size of 20\,s. Best results are in \textbf{bold}. 
}
\label{tab:cholec80_horizon_compact}
\setlength{\tabcolsep}{3pt}
\renewcommand{\arraystretch}{1.1}
\resizebox{\columnwidth}{!}{%
\begin{tabular}{@{}ll ccccc | ccccc@{}}
\toprule
& & \multicolumn{5}{c|}{$z_t^{\mathrm{next}}$ \textbf{Acc.}\,$\uparrow$} & \multicolumn{5}{c}{$T_t^{\mathrm{next}}$ \textbf{MAE}\,$\downarrow$} \\
\cmidrule(lr){3-7}\cmidrule(l){8-12}
\textbf{Split} & \textbf{Model} & \textbf{5} & \textbf{7} & \textbf{10} & \textbf{15} & \textbf{20} & \textbf{5} & \textbf{7} & \textbf{10} & \textbf{15} & \textbf{20} \\
\midrule
\multirow{3}{*}{40/40}
& Trans-SVNet      & 66.5 & 73.5 & 14.3 &  8.6 & 22.6 & 1.23 & 2.14 & 3.38 & 4.46 & 5.43 \\
& TSV-SurgTTE      & \textbf{81.0} & \textbf{79.9} & \textbf{79.8} & \textbf{77.7} & \textbf{79.9} & 1.19 & \textbf{1.81} & \textbf{3.04} & 5.34 & 8.87 \\
& R50-LFB-SurgTTE  & 72.1 & 71.4 & 69.5 & 71.6 & 71.7 & \textbf{1.18} & 2.09 & 3.11 & \textbf{4.31} & \textbf{5.28} \\
\midrule
\multirow{3}{*}{60/20}
& Trans-SVNet      & 68.6 & 68.3 & 49.4 &  8.4 & 18.6 & 1.15 & 2.35 & 3.51 & 4.26 & 4.91 \\
& TSV-SurgTTE      & \textbf{78.2} & \textbf{78.0} & \textbf{77.8} & \textbf{77.8} & \textbf{77.9} & \textbf{1.11} & \textbf{1.73} & 3.05 & 5.89 & 9.34 \\
& R50-LFB-SurgTTE  & 70.1 & 76.2 & 76.3 & 77.0 & 76.6 & 1.12 & 1.99 & \textbf{2.94} & \textbf{3.96} & \textbf{4.27} \\
\bottomrule
\end{tabular}%
}
\end{table}

\subsection{Distribution-Derived Confidence Scores}
\label{sec:eval_conf}

We evaluate SurgTTE's distribution-derived confidence scores on Cataract-1k-303 through sample-level visualizations, selective prediction, confidence--error correlation, and probabilistic calibration. We retain all test frames regardless of step-prediction correctness, excluding only those falling in the final boundary bin. Because final bin aggregates exceptionally long events with beyond-horizon targets clipped at $H_{\max}$, its inclusion would skew the evaluation away from ordinary timing errors. Immediate transitions (first bin) remain included.

\paragraph{Confidence score definitions.}
We use five confidence measures: $c_{\mathrm{peak}}$ and $c_{\mathrm{margin}}$ measure concentration around the leading bin, $\tilde{H}$ measures overall dispersion, and $\sigma_p^{2}$ and $w_{0.8}$ measure temporal spread over bin midpoints. Larger $c_{\mathrm{peak}}$ and $c_{\mathrm{margin}}$, together with smaller $\tilde{H}$, $\sigma_p^{2}$, and $w_{0.8}$, indicate sharper predictions. Detailed formulas are provided in the supplementary material.

\paragraph{Qualitative assessment: sample-level distributions.}
We stratify Cataract-1k-303 test samples into high, middle, and low confidence groups using peak probability $c_{\mathrm{peak}}$ and visualize representative cases in the supplement. These examples illustrate that the distribution shape provides an interpretable confidence signal, which we evaluate quantitatively below.

\begin{figure}[t]
    \centering
    \includegraphics[width=0.80\linewidth]{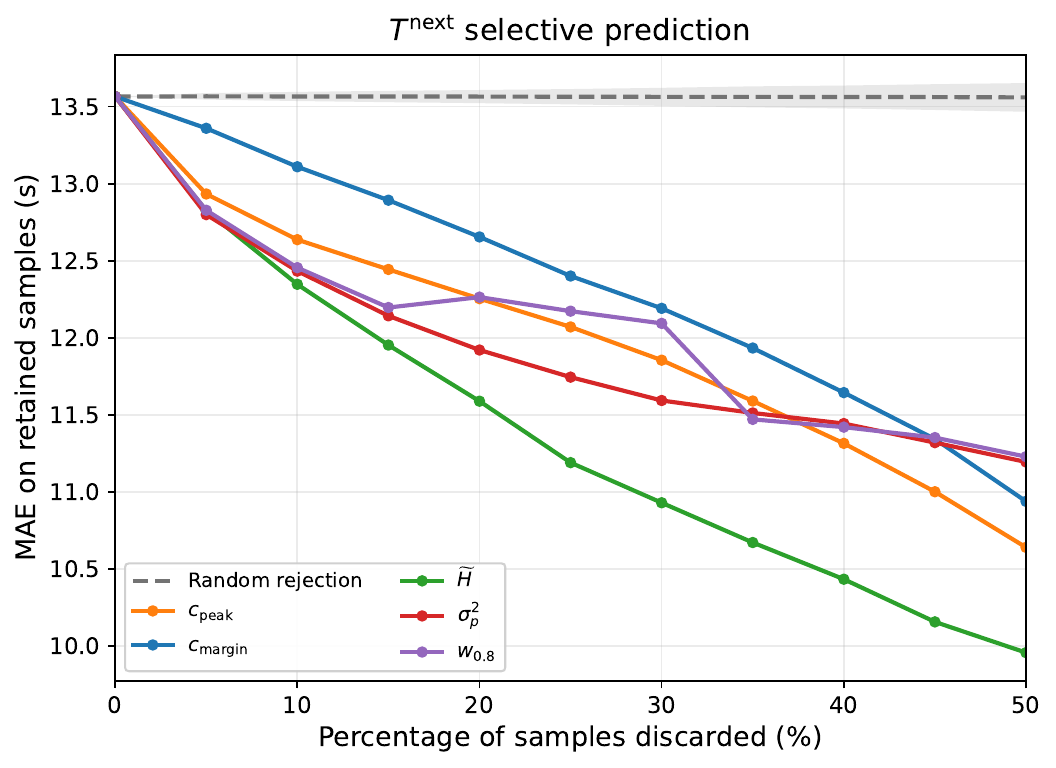}
    \caption{Selective prediction on Cataract-1k-303. Discarding low-confidence samples reduces $T^{\mathrm{next}}$ expectation-based MAE across all five distribution-derived confidence scores ($c_{\mathrm{peak}}$, $c_{\mathrm{margin}}$, $\tilde{H}$, $\sigma_p^{2}$, $w_{0.8}$).}
    \label{fig:selective_tnext}
\end{figure}

\paragraph{Selective prediction.}
Following selective prediction~\cite{geifman2017selective}, we rank Cataract-1k-303 $T^{\mathrm{next}}$ test samples by each confidence score and measure MAE on the retained predictions. In Fig.~\ref{fig:selective_tnext}, all five scores reduce MAE as low-confidence predictions are removed. Normalized entropy reduces MAE from 13.57\,s to 9.96\,s at 50\% coverage (26.6\%). The $T^{\mathrm{end}}$ analysis and threshold operating points are provided in the supplement.
In applications such as instrument preparation or workflow coordination, confidence thresholds could be used to provide predictions only when they are sufficiently reliable~\cite{kompa2021second,dvijotham2023enhancing}. Selecting thresholds for clinical use requires task- and site-specific evaluation.

\paragraph{Correlation analysis.}
Binning the confidence range and correlating mean confidence with mean error yields strong associations for all five metrics on Cataract-1k-303 ($|r|=0.933$--$0.978$ and $|\rho|=0.842$--$0.996$,  supplement). Binning reduces frame-level noise from ambiguous boundaries and better reflects the expected error at a given confidence level, which is relevant for threshold-based abstention. However, because binning can inflate correlation~\cite{robinson1950ecological,gehlke1934certain}, we do not treat these coefficients as calibration evidence.

\paragraph{Probabilistic calibration.}
We assess probabilistic calibration on Cataract-1k-303. Top-label Expected Calibration Error (ECE) bins predictions by their maximum probability and computes the sample-weighted mean absolute confidence--accuracy gap~\cite{guo2017calibration}. On the same 34,277-sample cohort, validation-fitted temperature scaling reduces joint $(z^{\mathrm{next}},T^{\mathrm{next}})$ ECE from 35.98\% to 4.24\% (95\% CI: 3.48--5.13\%) while preserving modal predictions. Because top-label ECE uses only the peak probability, the supplement evaluates the full ordered $T^{\mathrm{next}}$ and $T^{\mathrm{end}}$ PMFs using randomized-PIT/CDF coverage and recalibration~\cite{gneiting2007probabilistic,brockwell2007universal,kuleshov2018accurate}. Validation-fitted CDF recalibration reduces survival ECE from 5.57\%/6.30\% to 1.88\%/2.49\% for $T^{\mathrm{next}}$/ $T^{\mathrm{end}}$ respectively.
Distributional calibration metrics are undefined for deterministic regression outputs. 

\subsection{Ablation Studies}
\label{sec:ablations}
We present full ablation results on Cataract-1k-303 on time-bin resolution and multi-task joint learning in the supplement. Overall, SurgTTE is robust to bin sizes from 1 to 16\,s. We adopt a 10\,s bin to balance temporal resolution and prediction accuracy. Furthermore, jointly optimizing recognition and anticipation consistently improves temporal error metrics (TNS and TEC) across all cataract datasets compared to separate learning.

\section{Conclusion}

We present SurgTTE, an online framework that reframes surgical workflow anticipation from point-estimate regression to discrete time-to-event distributional modeling. In a single forward pass, our model jointly predicts the current surgical step, a competing-risks joint PMF over next-step identity and time-to-transition, and a distribution over time-to-end of the current step. This formulation provides superior anticipation accuracy across multiple surgical domains under matched feature representations, robust next-step anticipation that remains stable at long anticipation horizons, and single-pass confidence scores that discriminate prediction errors without sampling or ensembling. 
The contributions of individual modeling and training choices remain
to be fully disentangled. Future work will further explore unified training objectives that jointly optimize predictive accuracy and probabilistic calibration.

\clearpage

\section*{Acknowledgments}
This research was supported by grants from the National Institutes of Health, USA; NIH 1R01EB038734 and NIH 1R01EY033065. The content is solely the responsibility of the authors and does not necessarily represent the official views of the National Institutes of Health. This study was supported by an unrestricted grant from Research to Prevent Blindness to the Wilmer Eye Institute.

{
    \small
    \bibliographystyle{ieeenat_fullname}
    \bibliography{references}
}

\end{document}

\maketitle

\begin{abstract}
This document provides supplementary material for
\textit{SurgTTE: Distributional Time-to-Event Modeling for Online Surgical
Workflow Anticipation}. We report complementary analyses of intrinsic workflow
variability, the full Cholec80 horizon study, distribution-derived confidence
score definitions, selective prediction, confidence--error correlation, probabilistic
calibration, and ablations of time-bin resolution and joint
recognition--anticipation learning.
\end{abstract}

\newcommand{\horizonstudy}{%
\section{Horizon Study on Cholec80}
\label{supp:horizon}

We vary the maximum anticipation horizon $H_{\max}$ from 5 to 20
minutes on Cholec80 under both the 40/40 and the 60/20 video splits,
keeping time-bin size fixed to 20\,s.  Fig.~\ref{fig:horizon_study_cholec80} and Table~\ref{tab:horizon_full} provide the full
Cholec80 horizon study. Across both splits, SurgTTE-based variants maintain stable next-step identity prediction as $H_{\max}$ increases, while the regression-based Trans-SVNet baseline becomes unstable at longer horizons. Timing MAE generally increases with the prediction horizon, but it must be interpreted together with next-step accuracy. At 15\,min, Trans-SVNet has MAE of 267.43/255.66\,s (4.46/4.26\,min) on the 40/40 and 60/20 splits, yet its next-step accuracy is only 8.56\%/8.38\%. A seemingly accurate timing prediction is not meaningful when the next-step identity is incorrect, because the predicted time is associated with the wrong surgical event.

\begin{table}[t]
\centering
\caption{Horizon study on Cholec80.
We report next-step identity accuracy, Jaccard, precision, and recall
($z_t^{\mathrm{next}}$, \%, $\uparrow$), along with time-to-next-step MAE
($T_t^{\mathrm{next}}$, s, $\downarrow$), using observed transition times, as the maximum horizon $H_{\max}$
increases on both splits. Best results are in
\textbf{bold}.}
\label{tab:horizon_full}
\setlength{\tabcolsep}{3.0pt}
\renewcommand{\arraystretch}{1.05}
\resizebox{\columnwidth}{!}{%
\begin{tabular}{@{}c c l c c c c c@{}}
\toprule
\textbf{Split} & \textbf{$H_{\max}$} & \textbf{Model}
& \textbf{Acc} & \textbf{Jac}
& \textbf{Prec} & \textbf{Rec}
& \textbf{MAE} \\
\midrule
\multirow{15}{*}{\rotatebox[origin=c]{90}{40/40}}
& \multirow{3}{*}{5} & Trans-SVNet & 66.46 & 34.98 & 44.14 & 47.17 & 73.91 \\
&  & TSV-SurgTTE & \textbf{81.02} & \textbf{55.23} & \textbf{76.09} & \textbf{68.64} & 71.44 \\
&  & R50-LFB-SurgTTE & 72.10 & 50.03 & 64.48 & 66.10 & \textbf{70.75} \\
\cmidrule(lr){2-8}
& \multirow{3}{*}{7} & Trans-SVNet & 73.45 & 38.48 & 51.07 & 51.43 & 128.20 \\
&  & TSV-SurgTTE & \textbf{79.90} & \textbf{56.66} & \textbf{75.54} & \textbf{67.61} & \textbf{108.41} \\
&  & R50-LFB-SurgTTE & 71.40 & 46.53 & 63.07 & 62.91 & 125.18 \\
\cmidrule(lr){2-8}
& \multirow{3}{*}{10} & Trans-SVNet & 14.29 & 5.07 & 16.95 & 15.68 & 202.99 \\
&  & TSV-SurgTTE & \textbf{79.81} & \textbf{57.04} & \textbf{75.23} & \textbf{68.20} & \textbf{182.55} \\
&  & R50-LFB-SurgTTE & 69.52 & 45.13 & 61.04 & 62.17 & 186.76 \\
\cmidrule(lr){2-8}
& \multirow{3}{*}{15} & Trans-SVNet & 8.56 & 3.99 & 13.47 & 12.87 & 267.43 \\
&  & TSV-SurgTTE & \textbf{77.69} & \textbf{54.79} & \textbf{73.24} & \textbf{67.76} & 320.16 \\
&  & R50-LFB-SurgTTE & 71.57 & 49.10 & 63.69 & 65.22 & \textbf{258.45} \\
\cmidrule(lr){2-8}
& \multirow{3}{*}{20} & Trans-SVNet & 22.55 & 7.76 & 27.86 & 24.09 & 325.53 \\
&  & TSV-SurgTTE & \textbf{79.87} & \textbf{57.25} & \textbf{75.20} & \textbf{68.63} & 532.31 \\
&  & R50-LFB-SurgTTE & 71.65 & 46.62 & 62.94 & 63.72 & \textbf{316.89} \\
\midrule
\multirow{15}{*}{\rotatebox[origin=c]{90}{60/20}}
& \multirow{3}{*}{5} & Trans-SVNet & 68.58 & 33.09 & 47.19 & 41.34 & 69.01 \\
&  & TSV-SurgTTE & \textbf{78.24} & 48.98 & 63.56 & \textbf{65.16} & \textbf{66.48} \\
&  & R50-LFB-SurgTTE & 70.11 & \textbf{49.28} & \textbf{65.64} & 63.53 & 67.28 \\
\cmidrule(lr){2-8}
& \multirow{3}{*}{7} & Trans-SVNet & 68.33 & 28.99 & 34.72 & 42.84 & 141.02 \\
&  & TSV-SurgTTE & \textbf{77.99} & \textbf{56.59} & \textbf{73.75} & \textbf{66.30} & \textbf{103.67} \\
&  & R50-LFB-SurgTTE & 76.20 & 53.56 & 71.45 & 66.20 & 119.22 \\
\cmidrule(lr){2-8}
& \multirow{3}{*}{10} & Trans-SVNet & 49.40 & 20.10 & 36.36 & 33.12 & 210.87 \\
&  & TSV-SurgTTE & \textbf{77.81} & \textbf{56.09} & \textbf{73.67} & 65.76 & 183.11 \\
&  & R50-LFB-SurgTTE & 76.25 & 53.86 & 72.95 & \textbf{65.97} & \textbf{176.35} \\
\cmidrule(lr){2-8}
& \multirow{3}{*}{15} & Trans-SVNet & 8.38 & 4.30 & 14.74 & 14.55 & 255.66 \\
&  & TSV-SurgTTE & \textbf{77.80} & \textbf{56.17} & \textbf{73.82} & 66.31 & 353.12 \\
&  & R50-LFB-SurgTTE & 76.96 & 55.82 & 72.94 & \textbf{68.49} & \textbf{237.35} \\
\cmidrule(lr){2-8}
& \multirow{3}{*}{20} & Trans-SVNet & 18.64 & 6.31 & 24.69 & 22.07 & 294.85 \\
&  & TSV-SurgTTE & \textbf{77.92} & \textbf{55.72} & \textbf{74.30} & 65.40 & 560.46 \\
&  & R50-LFB-SurgTTE & 76.56 & 54.55 & 71.70 & \textbf{67.69} & \textbf{256.29} \\
\bottomrule
\end{tabular}%
}
\end{table}

\begin{figure*}[t]
    \centering
    \begin{subfigure}[t]{0.235\textwidth}
        \centering
        \includegraphics[width=\linewidth]{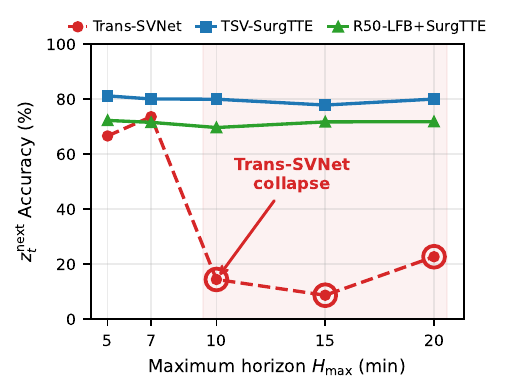}
        \caption{$z_t^{\mathrm{next}}$ Acc. 40/40}
        \label{fig:horizon_4040_znext_acc}
    \end{subfigure}
    \hspace{0.005\textwidth}
    \begin{subfigure}[t]{0.235\textwidth}
        \centering
        \includegraphics[width=\linewidth]{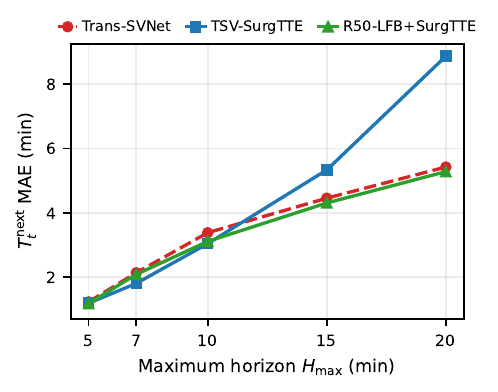}
        \caption{$T_t^{\mathrm{next}}$ MAE 40/40}
        \label{fig:horizon_4040_Tnext_mae}
    \end{subfigure}
    \hspace{0.005\textwidth}
    \begin{subfigure}[t]{0.235\textwidth}
        \centering
        \includegraphics[width=\linewidth]{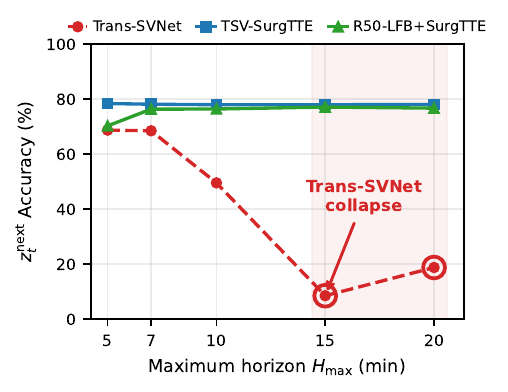}
        \caption{$z_t^{\mathrm{next}}$ Acc. 60/20}
        \label{fig:horizon_6020_znext_acc}
    \end{subfigure}
    \hspace{0.005\textwidth}
    \begin{subfigure}[t]{0.235\textwidth}
        \centering
        \includegraphics[width=\linewidth]{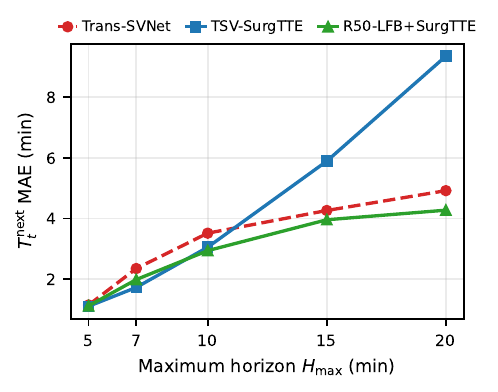}
        \caption{$T_t^{\mathrm{next}}$ MAE 60/20}
        \label{fig:horizon_6020_Tnext_mae}
    \end{subfigure}
    \vspace{-1mm}
    \caption{Horizon study on Cholec80. For both splits, as $H_{\max}$ increases, SurgTTE-based variants preserve next-step identity accuracy across horizons, whereas the regression-based Trans-SVNet baseline degrades at longer horizons. Timing MAE increases with horizon and should be interpreted together with next-step identity accuracy.}
    \label{fig:horizon_study_cholec80}
\end{figure*}
}

\section{Intrinsic Workflow Variability}
\label{supp:variability}

We analyze ground-truth surgical-step segments to characterize the intrinsic
variability of next-step identity and timing. Annotated background or transition intervals are skipped, and terminal segments without a successor are excluded. Transitions/video is the mean number of observed transitions between consecutive surgical-step segments per video, reported as mean $\pm$ standard deviation.
``Branching'' denotes current steps with multiple observed next steps.
$H(Z_{\mathrm{next}}\mid Z_{\mathrm{current}})$ is their conditional entropy. For each surgical step, we compute the coefficient of variation (CV) of its segment duration as the standard deviation divided by the mean. Median CV is the median of these step-level CVs within each dataset; larger values indicate greater relative variability in step duration.

\begin{table}[H]
\centering
\caption{Intrinsic workflow variability from ground-truth surgical-step segments.}
\label{tab:workflow_variability}
\scriptsize
\setlength{\tabcolsep}{3.2pt}
\renewcommand{\arraystretch}{1.05}
\resizebox{\columnwidth}{!}{%
\begin{tabular}{lccccc}
\toprule
\textbf{Dataset} & \textbf{Trans./video} & \textbf{Branching} & \textbf{$H$ (bits)} &  \textbf{Median CV} \\
\midrule
Cataract-1k-303 & $9.8\pm0.6$ & 8/9 & 0.37 & 0.66 \\
Cataract-101 & $10.6\pm1.2$ & 8/10 & 0.47 & 0.56 \\
D99 & $8.9\pm4.0$ & 11/11 & 1.30 & 0.86 \\
Cholec80 & $5.8\pm0.4$ & 3/7 & 0.35 & 0.73 \\
\bottomrule
\end{tabular}}
\end{table}

Cataract-1k-303 and Cataract-101 feature non-deterministic workflows, with 8/9 and 8/10 of the observed steps having multiple possible transitions. D99 is the most variable dataset, characterized by universal step branching, high conditional entropy (1.30 bits) and the highest median within-step CV. This inherent complexity underscores the D99 performance gains reported in the main paper.

\begin{figure*}[t]
\centering
\includegraphics[width=0.58\textwidth]{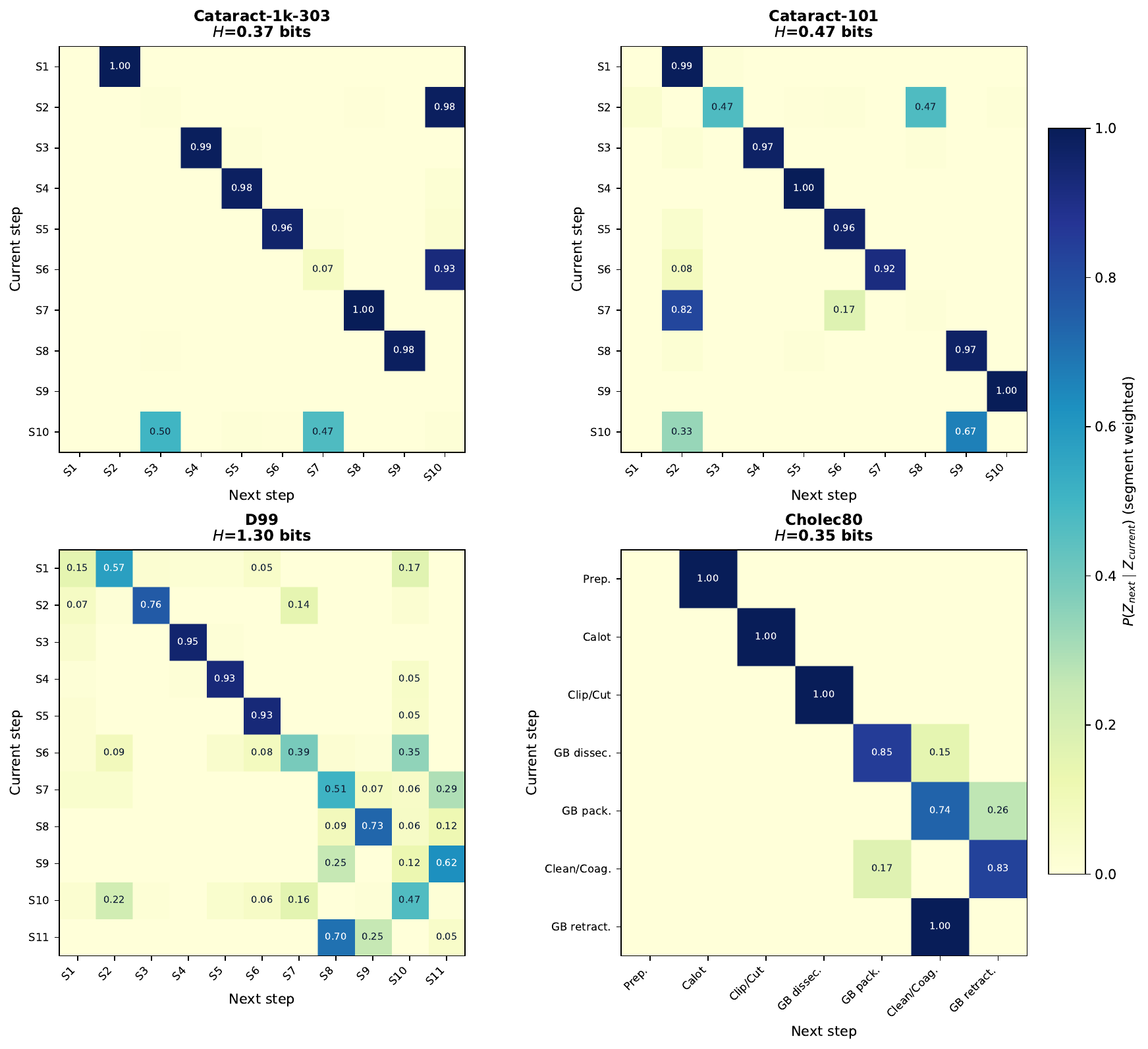}\\[-2mm]
\includegraphics[width=0.82\textwidth]{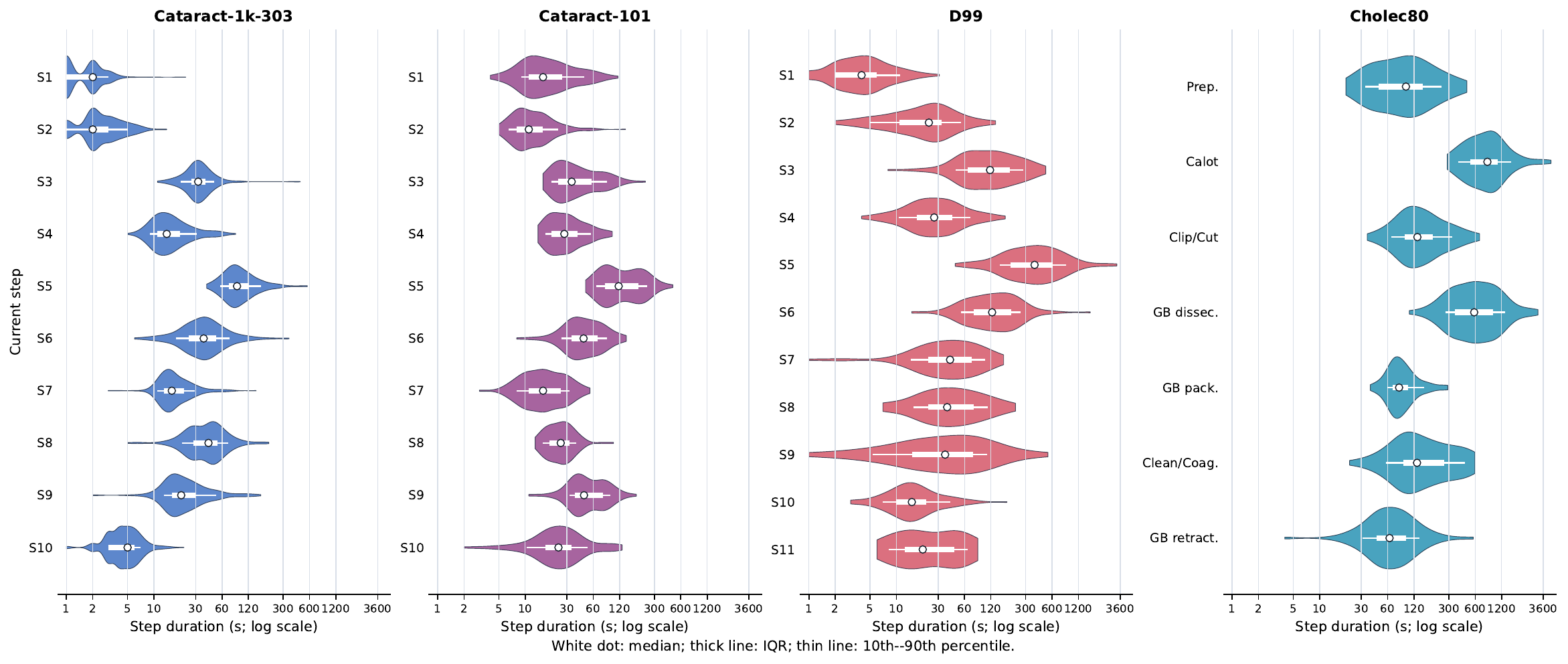}
\caption{Workflow transitions and step durations. Top: Empirical transition probabilities ($P(Z_{\mathrm{next}}\mid Z_{\mathrm{current}})$) for surgical steps, with background and terminal segments omitted. Bottom: Log-scale duration distributions showing medians (white dots), interquartile ranges (thick bars), and 10th--90th percentiles (thin lines). Transition branching shows that next-step identities are non-deterministic, while the broad duration spread confirms that predicting transition times is a complex task.}
\label{fig:workflow_variability}
\end{figure*}

Step durations vary within every dataset and across steps
(Fig.~\ref{fig:workflow_variability}), showing that current-step
identity alone does not determine transition timing.

\horizonstudy

\section{Distribution-Derived Confidence Scores}
\label{supp:conf}

All analyses retain Cataract-1k-303 test anchors regardless of
step-prediction correctness. We exclude only
final-bin targets because this bin combines exceptionally long events with beyond-horizon
events top-coded at $H_{\max}$. The resulting evaluation cohorts contain 34,277
$T^{\mathrm{next}}$ and 34,561 $T^{\mathrm{end}}$ frames.

\subsection{Confidence Score Definitions}
\label{supp:conf:def}

\paragraph{Predictive distribution.}
Confidence scores are computed from a discrete event-time probability mass function (PMF) $\rho=(\rho_1,\dots,\rho_B)$ for the head being evaluated.
For $b<B$, bin $b$ covers $[(b-1)\Delta,b\Delta)$;
the final bin pools all remaining durations.
We use midpoints $m_b=(b-\tfrac{1}{2})\Delta$
and edges $e_b=b\Delta$ ($e_0=0$).
The horizon and number of bins are head-specific.
The number of bins is $B=\lceil H_{\max}/\Delta\rceil$.

For the next-transition head, $\rho$ is the conditional time distribution of the predicted next step:
\begin{equation}
\rho_b
=
\frac{p_t(k^\star,b)}
{\sum_{b'=1}^{B}p_t(k^\star,b')},
\qquad
k^\star=
\arg\max_{k\in\mathcal{S}_{\mathrm{step}}}
\sum_{b=1}^{B}p_t(k,b).
\end{equation}
For the completion head, $\rho_b=q_t(b)$. In both cases, $\sum_b\rho_b=1$, with sorted probabilities $\rho_{(1)}\geq\rho_{(2)}\geq\cdots\geq\rho_{(B)}$ and cumulative mass $\Phi(b)=\sum_{j=1}^{b}\rho_j$.

\paragraph{Shape metrics.}
Peak probability, top-two margin, and normalized entropy summarize the shape of $\rho$ independently of bin location:
\begin{equation}
\begin{gathered}
c_{\mathrm{peak}}=\max_b\rho_b=\rho_{(1)},
\qquad
c_{\mathrm{margin}}=\rho_{(1)}-\rho_{(2)},
\\
\tilde{H}
=
-\frac{1}{\log B}
\sum_{b=1}^{B}\rho_b\log\rho_b .
\end{gathered}
\end{equation}
Here, $c_{\mathrm{peak}}$ is the largest bin probability, $c_{\mathrm{margin}}$ is the top-two separation, and $\tilde{H}\in[0,1]$ measures dispersion, with $0$ for a point mass and $1$ for the uniform distribution.

\paragraph{Temporal-spread metrics.}
Predictive variance and central 80\% prediction-interval width measure temporal spread after mapping bins to physical time:
\begin{equation}
\mu=\sum_{b=1}^{B}\rho_b m_b,
\qquad
\sigma_p^{2}=\sum_{b=1}^{B}\rho_b(m_b-\mu)^2 .
\end{equation}
With $b_q=\min\{b:\Phi(b)\geq q\}$ denoting the $q$-quantile bin,
\begin{equation}
w_{0.8}
=
e_{b_{0.9}}-e_{b_{0.1}-1}
=
\big(b_{0.9}-b_{0.1}+1\big)\Delta .
\end{equation}
Here, $\sigma_p^{2}$ measures spread over bin midpoints, while $w_{0.8}$ spans the lower edge of the $0.1$-quantile bin to the upper edge of the $0.9$-quantile bin.

\paragraph{Direction.}
Larger $c_{\mathrm{peak}}$ and $c_{\mathrm{margin}}$, and smaller $\tilde{H}$, $\sigma_p^{2}$, and $w_{0.8}$, indicate sharper and more confident predictions.

\subsection{Qualitative Assessment: Sample-Level Distributions}
\label{supp:conf:qual}
\begin{figure*}[t]
    \centering
    \includegraphics[width=1.0\textwidth]{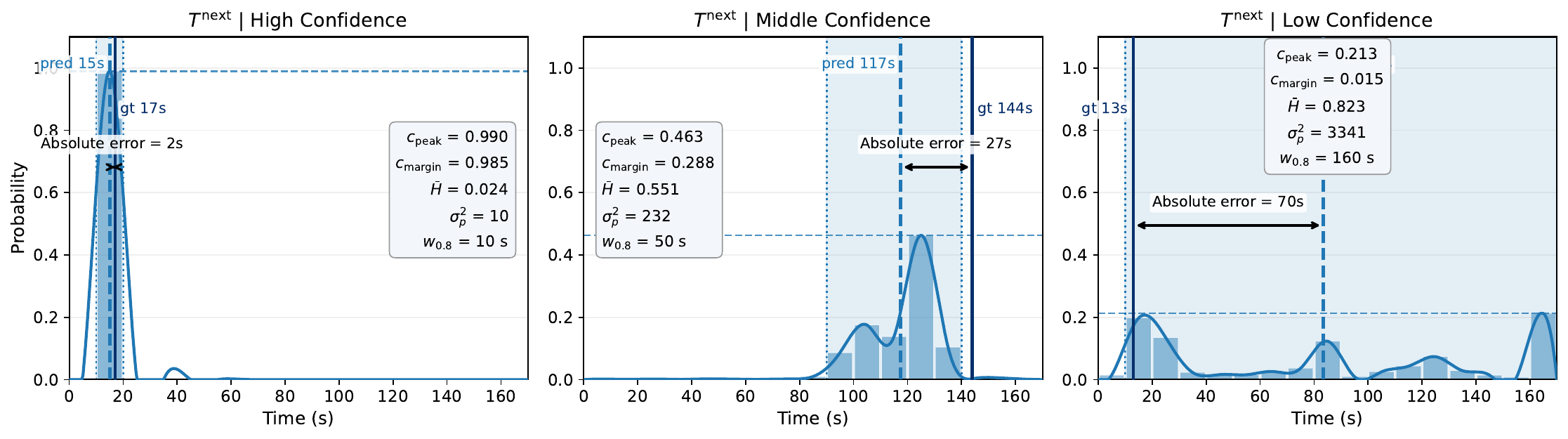}\\[-2mm]
    \includegraphics[width=1.0\textwidth]{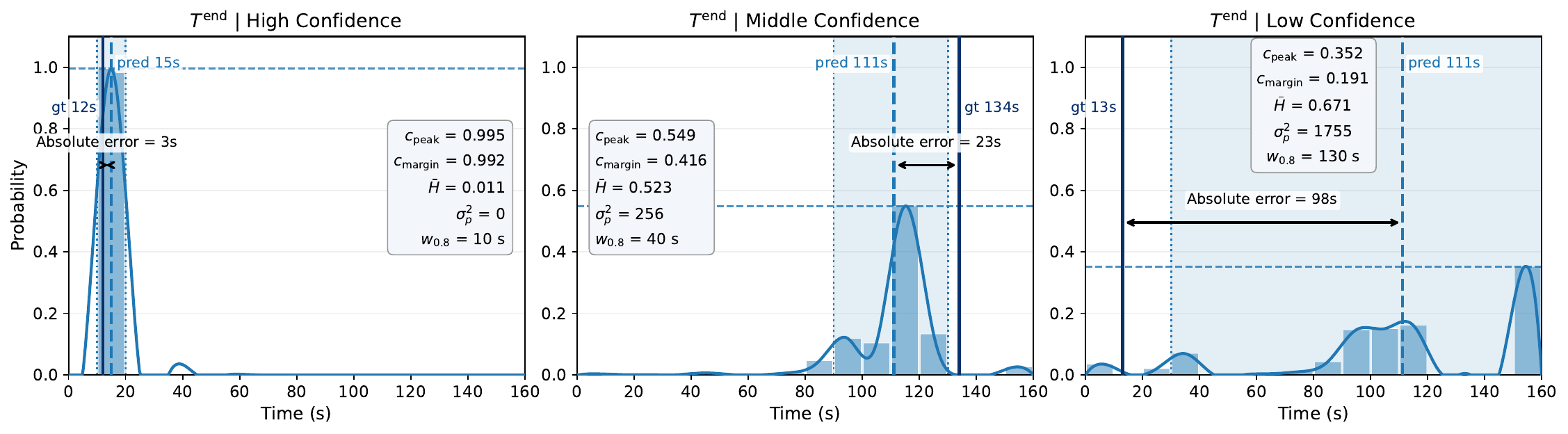}
    \caption{Example distributions on
    Cataract-1k-303. Top: $T^{\mathrm{next}}$; bottom: $T^{\mathrm{end}}$. For Cataract-1k-303, the next-transition and completion heads use discretization horizons of 170\,s and 160\,s, respectively, with a shared bin width of 10\,s, yielding 17 and 16 bins. Each figure shows the predicted event-time distribution, the expectation-decoded predicted time (dashed line), the ground truth time (solid line), and the distribution-derived confidence metrics. High-confidence predictions are sharp and localized, while low-confidence predictions are more diffuse or multi-modal, reflecting temporal ambiguity in the predicted distribution.}
    \label{fig:sample_dist}
\end{figure*}

We stratify Cataract-1k-303 test samples into high, middle, and low
confidence groups by peak probability $c_{\mathrm{peak}}$. Representative
$T^{\mathrm{next}}$ and $T^{\mathrm{end}}$ PMFs in
Fig.~\ref{fig:sample_dist} illustrate the distribution shapes.

\subsection{Selective Prediction}
\label{supp:conf:select}
We rank predictions by each confidence score, retain the most confident
subset at coverages from 50\% to 100\%, and measure expectation-based MAE on
the retained set~\cite{el2010foundations,geifman2017selective}. 

\begin{figure*}[t]
\centering
\begin{minipage}{0.88\textwidth}
\centering

\begin{minipage}{0.48\linewidth}
    \centering
    \includegraphics[width=\linewidth]{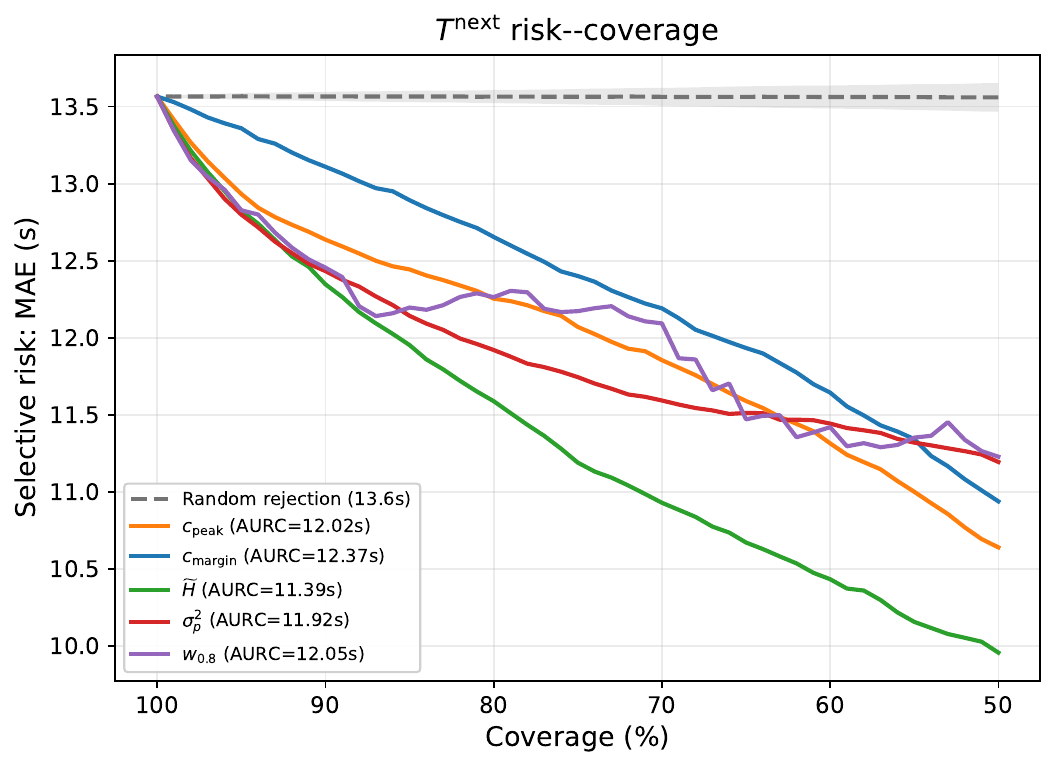}\\[-1mm]
    {\small (a) $T^{\mathrm{next}}$ risk--coverage}
\end{minipage}
\hfill
\begin{minipage}{0.48\linewidth}
    \centering
    \includegraphics[width=\linewidth]{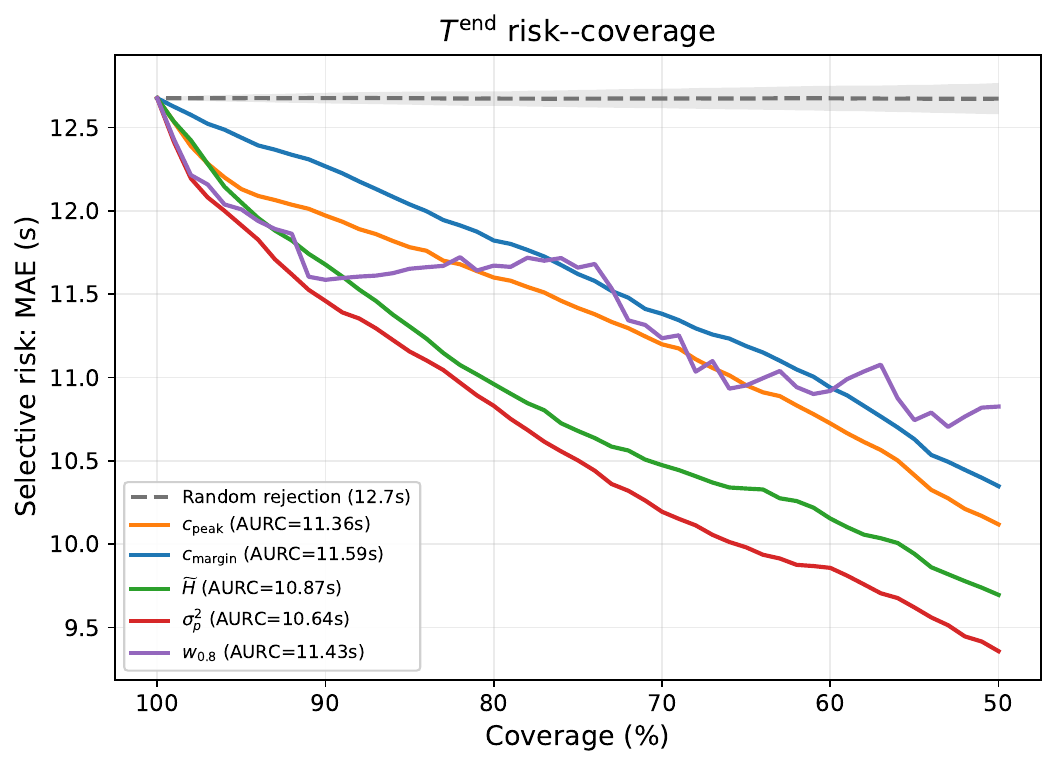}\\[-1mm]
    {\small (b) $T^{\mathrm{end}}$ risk--coverage}
\end{minipage}

\vspace{2mm}

\begin{minipage}{0.48\linewidth}
    \centering
    \includegraphics[width=\linewidth]{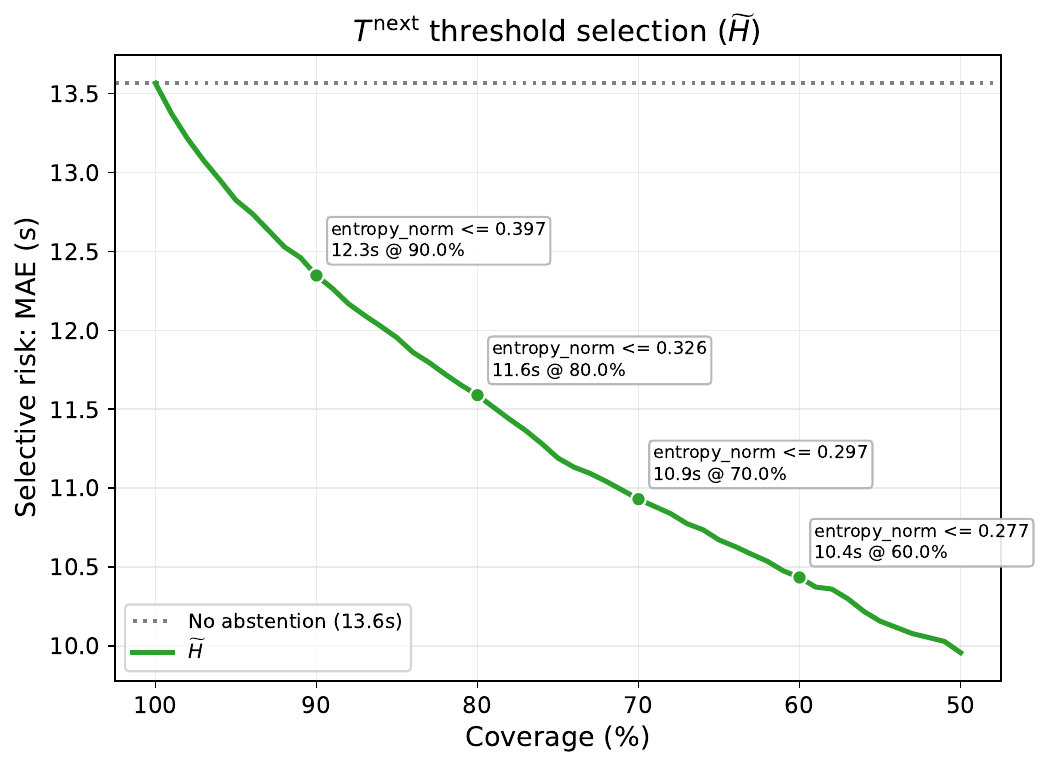}\\[-1mm]
    {\small (c) $T^{\mathrm{next}}$ threshold selection with $\tilde{H}$}
\end{minipage}
\hfill
\begin{minipage}{0.48\linewidth}
    \centering
    \includegraphics[width=\linewidth]{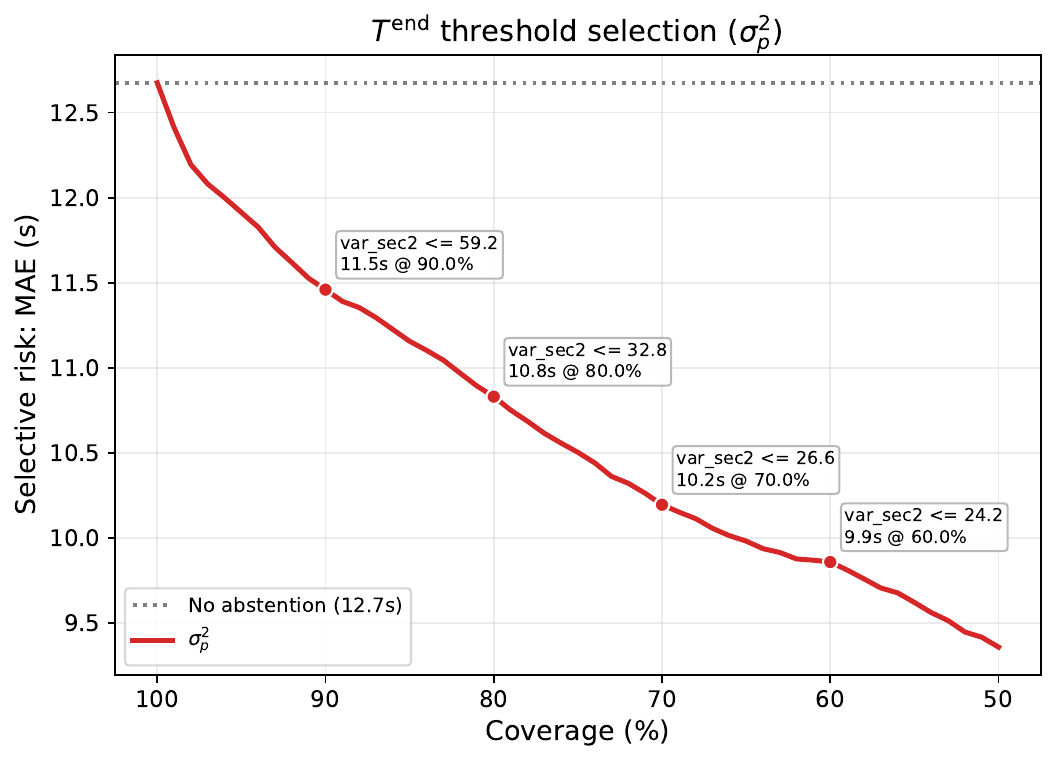}\\[-1mm]
    {\small (d) $T^{\mathrm{end}}$ threshold selection with $\sigma_p^2$}
\end{minipage}

\end{minipage}

\caption{Risk--coverage analysis on Cataract-1k-303. Risk is expectation-based MAE and coverage is the retained fraction. All eligible anchors and the first time bin are included; only anchors assigned to the final horizon bin are excluded. Normalized entropy gives the lowest $T^{\mathrm{next}}$ AURC, and predictive variance gives the lowest $T^{\mathrm{end}}$ AURC.}
\label{fig:risk_coverage}
\end{figure*}

\label{supp:conf:rc}
Figure~\ref{fig:risk_coverage} shows that confidence-based retention
reduces risk relative to random rejection. 
Table~\ref{tab:aurc} summarizes performance across the full coverage range,
and Table~\ref{tab:threshold_tnext} gives example normalized-entropy operating
points. 
These operating points illustrate the trade-off between coverage and timing error on this dataset. Thresholds for clinical use require
independent, task- and site-specific validation.

\begin{table}[t]
\centering
\caption{Area under the risk--coverage curve (AURC) on Cataract-1k-303. AURC is mean selective MAE over 50--100\% coverage (lower is better); reduction is relative to random retention. AURC is reported in seconds.}
\label{tab:aurc}
\footnotesize
\setlength{\tabcolsep}{4.5pt}
\renewcommand{\arraystretch}{0.98}
\begin{tabular}{@{}lcccc@{}}
\toprule
 & \multicolumn{2}{c}{$T^{\mathrm{next}}$}
 & \multicolumn{2}{c}{$T^{\mathrm{end}}$} \\
\cmidrule(lr){2-3}\cmidrule(lr){4-5}
\textbf{Criterion} & \textbf{AURC} & \textbf{Red.}
          & \textbf{AURC} & \textbf{Red.} \\
 & $\downarrow$ & $\uparrow$
 & $\downarrow$ & $\uparrow$ \\
\midrule
Random rejection      & 13.57 & -- & 12.68 & -- \\
$\tilde{H}$           & \textbf{11.39} & 16.1\% & 10.87 & 14.2\% \\
$c_{\mathrm{peak}}$   & 12.02 & 11.4\% & 11.36 & 10.4\% \\
$w_{0.8}$             & 12.05 & 11.1\% & 11.43 & 9.8\% \\
$\sigma_p^2$          & 11.92 & 12.1\% & \textbf{10.64} & 16.1\% \\
$c_{\mathrm{margin}}$ & 12.37 & 8.8\% & 11.59 & 8.6\% \\
\bottomrule
\end{tabular}
\end{table}

\begin{table}[t]
\centering
\caption{Example $T^{\mathrm{next}}$ normalized-entropy operating points on Cataract-1k-303. Reduction is relative to no abstention on the same 34,277-anchor cohort.}
\label{tab:threshold_tnext}
\footnotesize
\setlength{\tabcolsep}{5.5pt}
\renewcommand{\arraystretch}{0.98}
\begin{tabular}{@{}lccc@{}}
\toprule
\textbf{Threshold} & \textbf{Coverage}
& \textbf{MAE} & \textbf{Red.} \\
 & \textbf{(\%)} & \textbf{(s)} & \textbf{(\%)} \\
\midrule
No abstention & 100 & 13.57 & -- \\
$\tilde{H}\leq0.397$ & 90 & 12.35 & 9.0 \\
$\tilde{H}\leq0.326$ & 80 & 11.59 & 14.6 \\
$\tilde{H}\leq0.297$ & 70 & 10.93 & 19.4 \\
$\tilde{H}\leq0.277$ & 60 & 10.43 & 23.1 \\
\bottomrule
\end{tabular}
\end{table}

\subsection{Correlation Analysis}
\label{supp:conf:corr}
\begin{figure*}[t]
  \centering
  \begin{subfigure}[t]{0.19\textwidth}
    \centering
    \includegraphics[width=\linewidth]{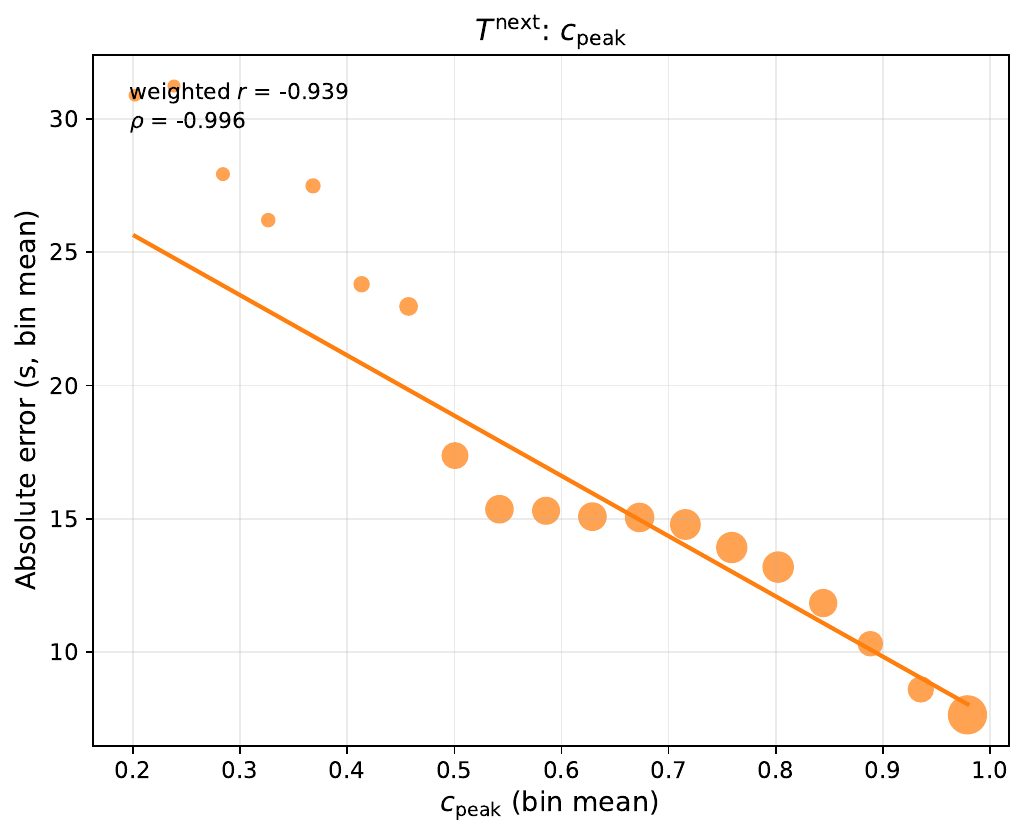}
    \caption{$c_{\mathrm{peak}}$}
  \end{subfigure}\hfill
  \begin{subfigure}[t]{0.19\textwidth}
    \centering
    \includegraphics[width=\linewidth]{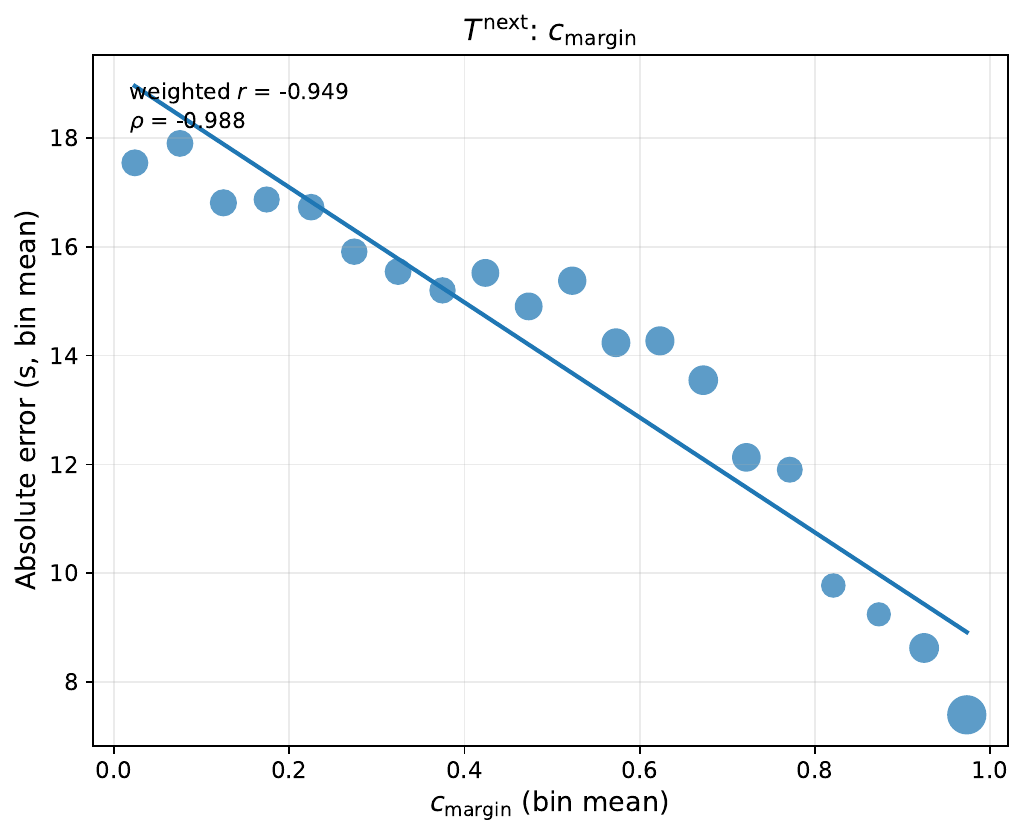}
    \caption{$c_{\mathrm{margin}}$}
  \end{subfigure}\hfill
  \begin{subfigure}[t]{0.19\textwidth}
    \centering
    \includegraphics[width=\linewidth]{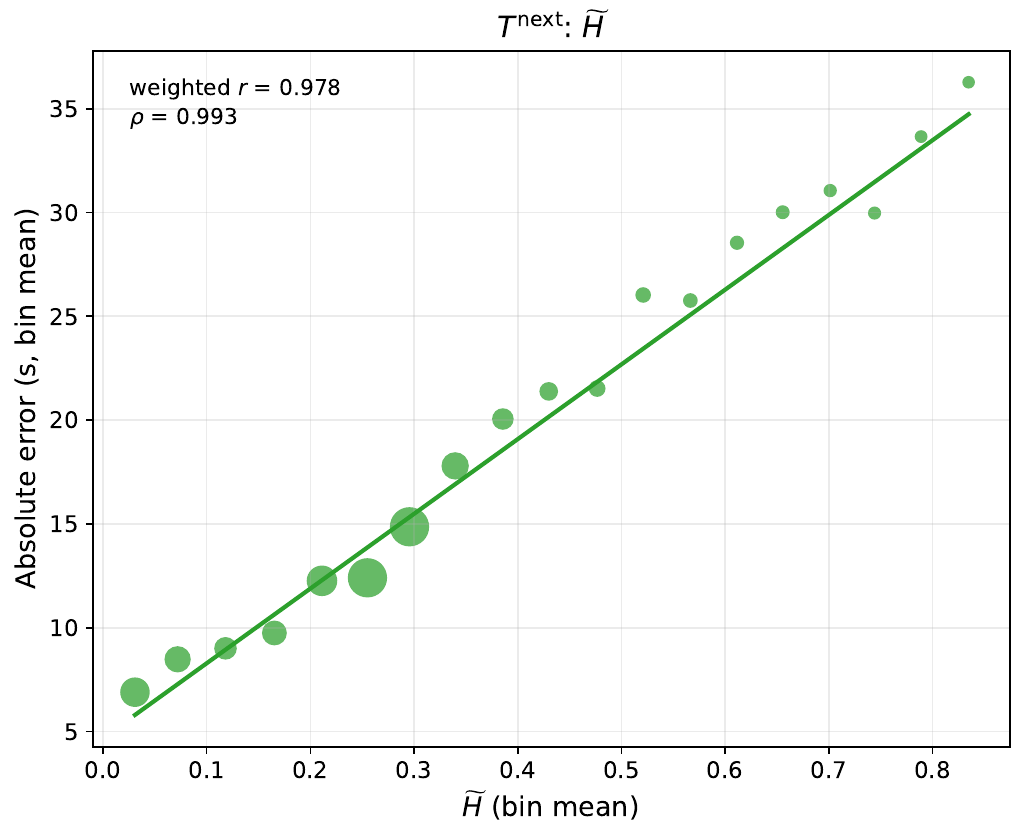}
    \caption{$\tilde{H}$}
  \end{subfigure}\hfill
  \begin{subfigure}[t]{0.19\textwidth}
    \centering
    \includegraphics[width=\linewidth]{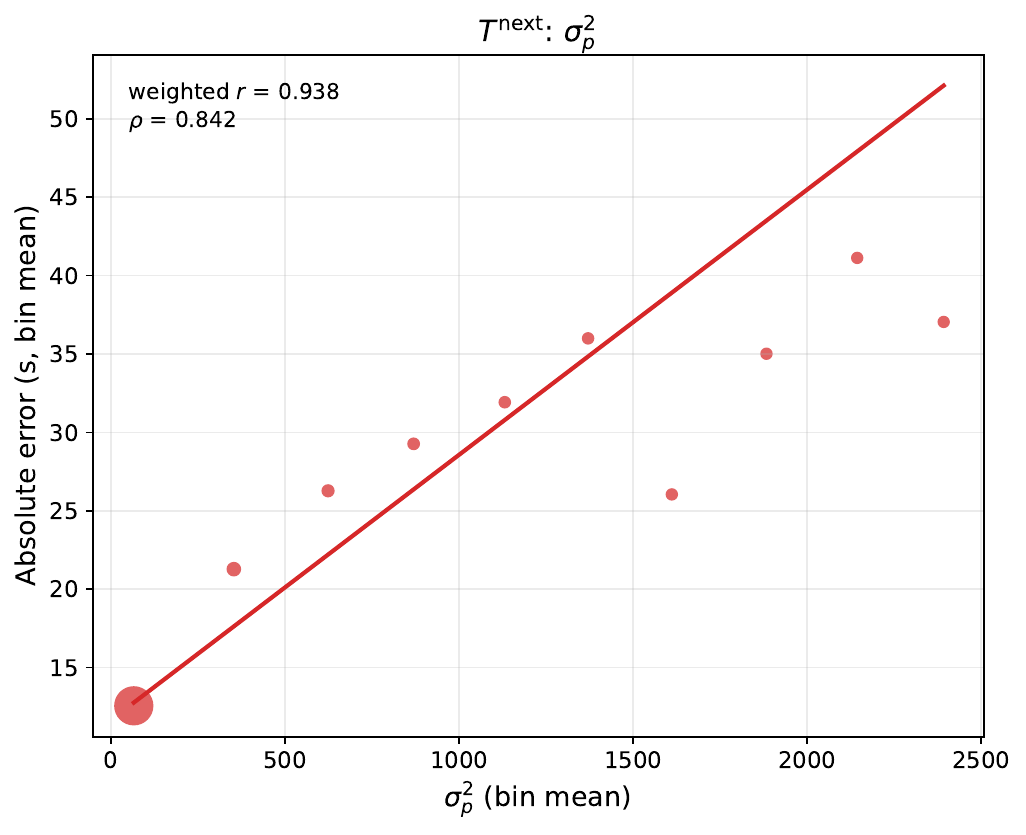}
    \caption{$\sigma_p^{2}$}
  \end{subfigure}\hfill
  \begin{subfigure}[t]{0.19\textwidth}
    \centering
    \includegraphics[width=\linewidth]{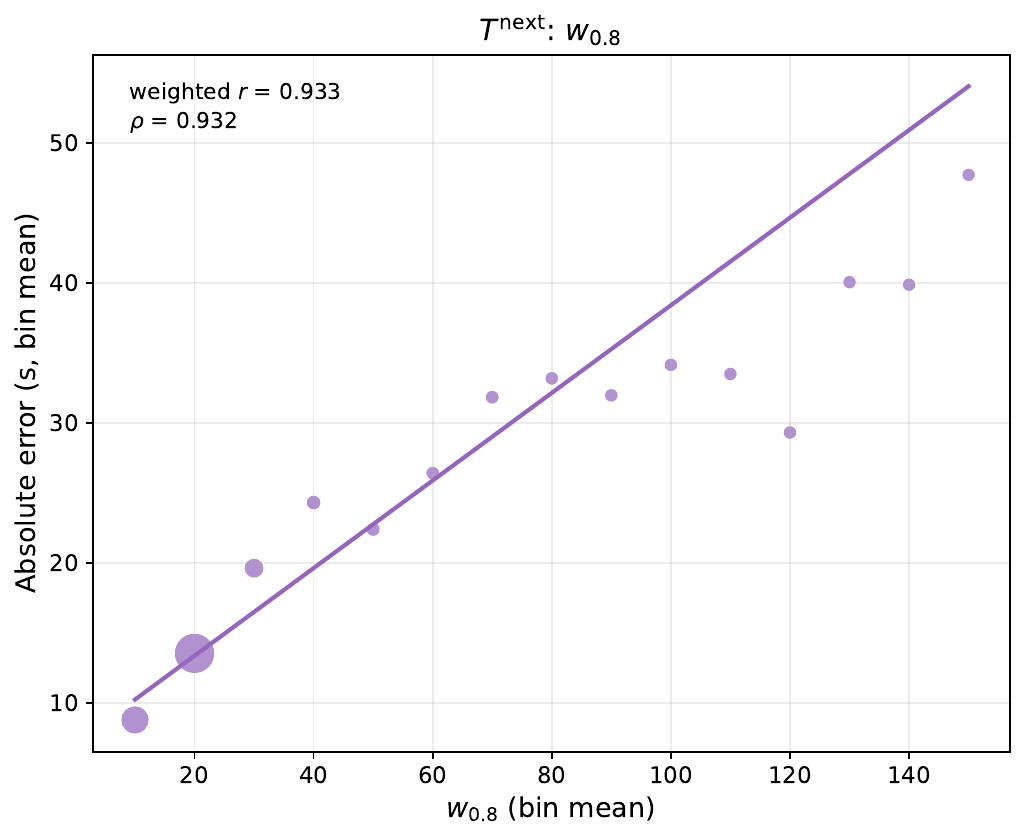}
    \caption{$w_{0.8}$}
  \end{subfigure}
  \caption{Binned expectation-based MAE for $T^{\mathrm{next}}$ against five distribution-derived scores on Cataract-1k-303. Marker size is bin count. Pearson $r$ is count-weighted; Spearman $\rho$ is computed across retained bin means.}
  \label{fig:confidence_metrics}
\end{figure*}

Frame-level timing errors are noisy because of ambiguous boundaries and natural workflow variability, so we bin predictions to assess whether confidence scores track expected error. We partition each score into 20 equal-width bins, retain bins with at least
20 samples, and correlate bin-mean score with bin-mean expectation-based
absolute error.
Figure~\ref{fig:confidence_metrics} gives count-weighted Pearson
$|r|=0.933$--$0.978$ and Spearman $|\rho|=0.842$--$0.996$. 

\subsection{Probabilistic Calibration}
\label{supp:calibration}

\paragraph{Top-label ECE.}
We report top-label expected calibration error (ECE) for the all-cause time
marginal $r_b=\sum_k p(k,b)$, the completion PMF $q(b)$, and the joint PMF
$p(k,b)$. 
Following standard top-label ECE, we treat each time bin (or each event--time-bin pair for the joint output) as a class. Confidence is the probability assigned to the predicted class, and ECE is the sample-weighted absolute difference between confidence and empirical accuracy (the fraction of correct predictions) over 15 equal-width confidence intervals~\cite{guo2017calibration}.
A separate scalar temperature
is selected for each output by minimizing validation ECE,
\begin{equation}
\widetilde p_j(T)=\frac{p_j^{1/T}}{\sum_k p_k^{1/T}},
\end{equation}
and then applied unchanged to the test split. This monotone transform preserves
the modal prediction. Calibration uses 31 validation videos and is evaluated on the disjoint 91-video test split.

\begin{table}[t]
\centering
\caption{Top-label 15-bin ECE on Cataract-1k-303. CIs are 95\%
video-bootstrap intervals (500 resamples); $T$ is fitted only on validation
data.}
\label{tab:calibration_ece}
\scriptsize
\setlength{\tabcolsep}{4pt}
\begin{tabular}{lccc}
\toprule
\textbf{Output} & \textbf{Raw ECE} & \textbf{Calibrated ECE [CI]} & \textbf{$T$} \\
\midrule
$T^{\mathrm{next}}$ marginal & 33.78\% & 5.84\% [5.29, 7.08] & 2.68 \\
$T^{\mathrm{end}}$ & 34.85\% & 6.96\% [6.21, 8.08] & 4.84 \\
Joint $(z^{\mathrm{next}},T^{\mathrm{next}})$ & 35.98\% & 4.24\% [3.48, 5.13] & 2.06 \\
\bottomrule
\end{tabular}
\end{table}

Temperature scaling fitted on the validation set reduces ECE for all three outputs on the test set without changing their modal predictions. Regression-based methods provide only point estimates rather than predictive distributions, so ECE is not applicable to them. 

\paragraph{Whole-distribution calibration.}

Top-label ECE evaluates only the probability assigned to the most likely time bin. We therefore additionally evaluate calibration of the complete ordered time PMFs. Survival ECE compares predicted cumulative event probabilities, $\Pr(T\leq b)$, with observed event frequencies across time thresholds and averages the discrepancy over the prediction horizon. For the discrete PMFs, we use the randomized probability integral transform (PIT), $U=F(y^-)+Vp(y)$, where $V\sim\mathcal{U}(0,1)$. A calibrated predictive distribution produces
uniformly distributed PIT values and therefore satisfies $\Pr(U\leq q)=q$~\cite{gneiting2007probabilistic,brockwell2007universal}.

\begin{figure*}[t]
    \centering
    \includegraphics[width=0.94\textwidth]{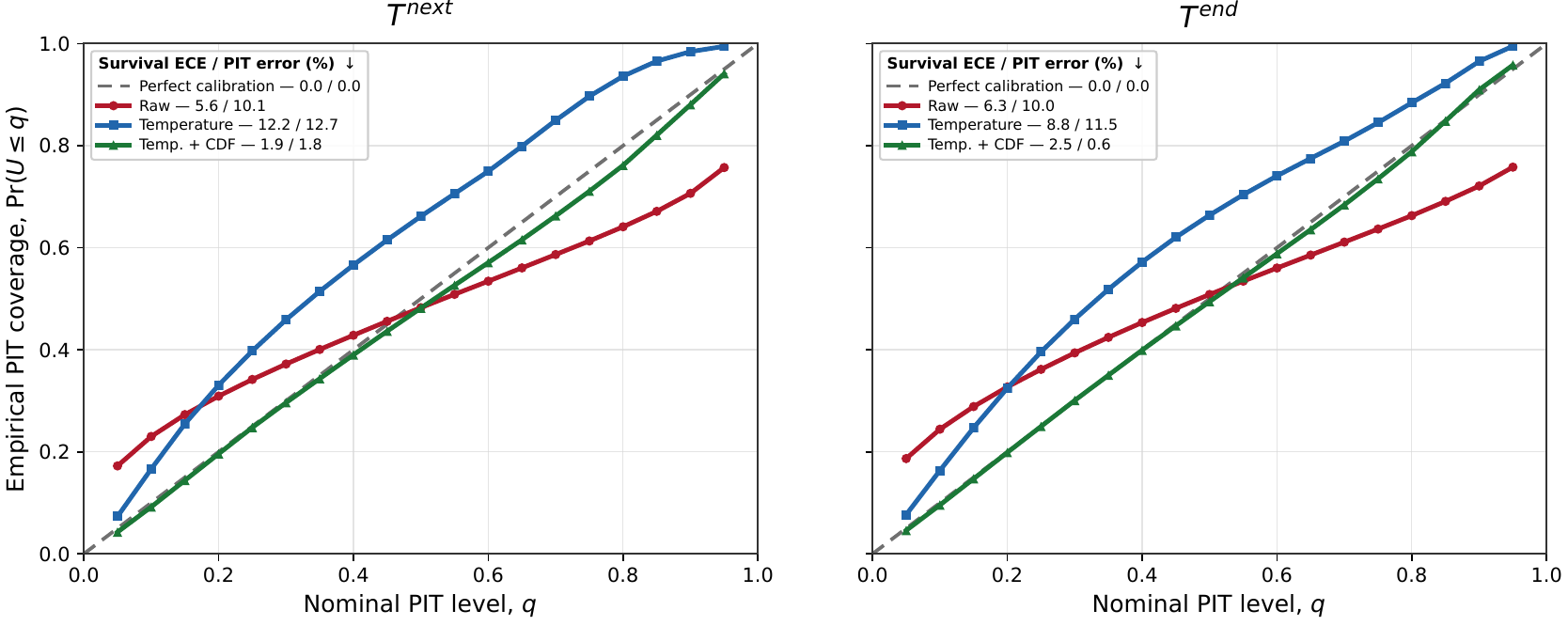}
    \caption{Distribution calibration of $T^{\mathrm{next}}$ and $T^{\mathrm{end}}$. The curves compare empirical randomized-PIT coverage, $\Pr(U\leq q)$, with the nominal PIT level $q$; the diagonal denotes perfect calibration. Legends report 15-bin Survival ECE and randomized-PIT error in percent (lower is better). Post-hoc calibration was fitted on validation data and applied unchanged to the test set.}
    \label{fig:distribution_calibration}
\end{figure*}

On non-terminal test frames, the raw PMFs already exhibit reasonable survival calibration: the 15-bin Survival ECE is 5.57\% for $T^{\mathrm{next}}$ and 6.30\% for $T^{\mathrm{end}}$. Their randomized-PIT errors are 10.11\% and 10.05\%, respectively. To determine whether this error can be corrected without retraining the
prediction model, we apply temperature scaling followed by a monotonic CDF recalibration map fitted exclusively on the validation set and applied unchanged to the test set~\cite{kuleshov2018accurate}. This reduces Survival ECE to 1.88\%/2.49\% and randomized-PIT error to
1.80\%/0.63\% for $T^{\mathrm{next}}$/$T^{\mathrm{end}}$. Figure~\ref{fig:distribution_calibration} shows the corresponding PIT coverage curves.

\section{Ablation Studies}
\label{supp:ablation}

\subsection{Sensitivity to Time-Bin Resolution}
\label{supp:ablation:bin}

We evaluate time-bin sizes $\Delta\in\{1,5,10,16\}$\,s on
Cataract-1k-303 (Table~\ref{tab:bin_size_ablation}). All rows use PMF
expectations and the fixed-horizon benchmark protocol from the main paper. The
10-s configuration gives the lowest IBS for both heads and the lowest TEC MAE,
while its TNS MAE is within 0.11\,s of the minimum, balancing point error,
distributional quality, and temporal resolution.

\subsection{Joint vs. Separate Learning}
\label{supp:ablation:joint}

Table~\ref{tab:ablation_joint_vs_separate} compares joint and separate
recognition--anticipation training. Joint learning reduces TNS and TEC MAE and
IBS on all three datasets. It also improves current- and next-step accuracy on
Cataract-1k-303 and Cataract-101. On D99, the two accuracies decrease by 0.37
and 0.83 points, respectively, while all four timing metrics improve.

\begin{table}[t]
\centering
\caption{Effect of time-bin size on Cataract-1k-303 under expectation-based
MAE. TNS: time-to-next-step; TEC: time-to-end-of-current-step. Best results per
column are in \textbf{bold}.}
\label{tab:bin_size_ablation}
\setlength{\tabcolsep}{6.0pt}
\renewcommand{\arraystretch}{1.05}
\resizebox{0.85\columnwidth}{!}{%
\begin{tabular}{lcccc}
\toprule
\multirow{2}{*}{\textbf{Bin Size (s)}}
& \multicolumn{2}{c}{\textbf{TNS} ($\downarrow$)}
& \multicolumn{2}{c}{\textbf{TEC} ($\downarrow$)} \\
\cmidrule(lr){2-3}\cmidrule(lr){4-5}
& \textbf{MAE (s)} & \textbf{IBS}
& \textbf{MAE (s)} & \textbf{IBS} \\
\midrule
1  & 17.85 & 0.0850 & 15.82 & 0.0876 \\
5  & \textbf{17.14} & 0.0886 & 15.96 & 0.0871 \\
10 & 17.25 & \textbf{0.0847} & \textbf{15.67} & \textbf{0.0833} \\
16 & 17.72 & 0.0927 & 17.05 & 0.0859 \\
\bottomrule
\end{tabular}%
}
\end{table}

\begin{table}[t]
\centering
\caption{Ablation of joint recognition--anticipation learning.
``Separate'' decouples current-step recognition and time-to-event anticipation,
while ``Joint'' learns them together. Best results per block are in \textbf{bold}.}
\label{tab:ablation_joint_vs_separate}
\setlength{\tabcolsep}{4.5pt}
\renewcommand{\arraystretch}{1.05}
\resizebox{\columnwidth}{!}{%
\begin{tabular}{@{}llcccc@{}}
\toprule
\multirow{2}{*}{\textbf{Dataset}} & \multirow{2}{*}{\textbf{Setting}}
& \textbf{SR Acc $\uparrow$}
& \textbf{NSC Acc $\uparrow$}
& \textbf{TNS $\downarrow$}
& \textbf{TEC $\downarrow$} \\
& & \textbf{(\%)} & \textbf{(\%)} & \textbf{MAE (s) / IBS} & \textbf{MAE (s) / IBS} \\
\midrule
\multirow{2}{*}{Cataract-1k-303}
& Separate & 82.77 & 80.22 & 20.41 / 0.1550 & 23.24 / 0.0966 \\
& Joint    & \textbf{90.30} & \textbf{87.43} & \textbf{17.25} / \textbf{0.0847} & \textbf{15.67} / \textbf{0.0833} \\
\midrule
\multirow{2}{*}{Cataract-101}
& Separate & 86.67 & 81.57 & 24.23 / 0.1729 & 29.28 / 0.1271 \\
& Joint    & \textbf{90.47} & \textbf{87.81} & \textbf{23.25} / \textbf{0.1019} & \textbf{23.49} / \textbf{0.1134} \\
\midrule
\multirow{2}{*}{D99}
& Separate & \textbf{77.60} & \textbf{60.88} & 207.43 / 0.2683 & 187.25 / 0.1690 \\
& Joint    & 77.23 & 60.05 & \textbf{187.36} / \textbf{0.1541} & \textbf{174.84} / \textbf{0.1594} \\
\bottomrule
\end{tabular}%
}
\end{table}

\FloatBarrier
{\footnotesize
\bibliographystyle{ieeenat_fullname}
\bibliography{references}
}

%% file: preamble.tex
\usepackage[utf8]{inputenc}
\usepackage[T1]{fontenc}

\usepackage{multirow}